%% file: main.tex
\pdfoutput=1
\documentclass[journal,10pt]{IEEEtran}
\usepackage[T1]{fontenc}
\usepackage{amsmath,amssymb}
\usepackage{graphicx}
\usepackage{booktabs}
\usepackage{multirow}
\usepackage{makecell}
\usepackage{threeparttable}
\usepackage{array}
\usepackage[table]{xcolor}
\usepackage{tikz}
\usetikzlibrary{positioning,arrows.meta,fit,backgrounds,calc}
\usepackage{url}
\usepackage{microtype}
\usepackage[hidelinks,breaklinks=true]{hyperref}
\usepackage[capitalise,nameinlink]{cleveref}
\hypersetup{
  pdftitle={Gender-Aware Explainable AI for Parkinson's Disease Detection from Speech: A Speaker-Level Re-evaluation with Bias Mitigation},
  pdfauthor={Parisa Rostami and Aishwarya Fursule},
  pdfkeywords={Parkinson's disease, speech biomarkers, algorithmic fairness, sex and gender differences, data leakage, explainable AI, SHAP, bias mitigation}}
\crefname{table}{Table}{Tables}
\crefname{figure}{Fig.}{Figs.}
\crefname{section}{Section}{Sections}
\crefname{appendix}{Appendix}{Appendices}

\definecolor{cF}{HTML}{CC5A71}
\definecolor{cM}{HTML}{2E6F9E}
\definecolor{cbox}{HTML}{F3F6FA}
\definecolor{cedge}{HTML}{4A6A8A}

\newcommand{\HC}{HC}
\newcommand{\PD}{PD}

\input{tables/numbers}

\makeatletter
\DeclareRobustCommand{\_}{\ifmmode\nfss@text{\textunderscore}\else\textunderscore\allowbreak\fi}
\makeatother

\begin{document}

\input{sections/title}
\input{sections/introduction}
\input{sections/related}
\input{sections/materials}
\input{sections/methods}
\input{sections/results}

\input{sections/discussion}

\input{sections/conclusion}

\appendices
\input{sections/appendix}

\section*{Acknowledgment}
The authors thank Sakar \textit{et al.} for making the dataset public.

\bibliographystyle{IEEEtran}
\bibliography{references}

\end{document}

%% file: tables/numbers.tex
\newcommand{\NtestRec}{227}
\newcommand{\NtestShared}{194}
\newcommand{\PctTestShared}{85.5}
\newcommand{\NtestSpk}{162}
\newcommand{\NtestSpkShared}{151}
\newcommand{\PctTestSpkShared}{93.2}
\newcommand{\ReidPct}{67.5}
\newcommand{\ReidChance}{0.26}

\newcommand{\ReRunXgbAcc}{0.872}

\newcommand{\SplitRecAccMean}{0.885}

\newcommand{\SplitRecFracAboveAward}{54}
\newcommand{\SplitSpkAccMean}{0.829}

\newcommand{\SplitSpkAccMin}{0.750}
\newcommand{\SplitSpkAccMax}{0.886}
\newcommand{\SplitSpkFracAboveAward}{1}

\newcommand{\ProtoDaucLr}{+0.059}

\newcommand{\ProtoDaucKnn}{+0.101}

\newcommand{\ProtoDaucEt}{+0.106}

\newcommand{\ProtoDaucMin}{0.059}
\newcommand{\ProtoDaucMax}{0.106}
\newcommand{\ProtoDaccMin}{0.025}
\newcommand{\ProtoDaccMax}{0.075}

\newcommand{\BXgbAuc}{0.877}
\newcommand{\BXgbAucLo}{0.833}
\newcommand{\BXgbAucHi}{0.916}
\newcommand{\BXgbBacc}{0.784}
\newcommand{\BXgbBaccLo}{0.741}
\newcommand{\BXgbBaccHi}{0.828}

\newcommand{\BXgbSpec}{0.766}

\newcommand{\BXgbRecAuc}{0.857}

\newcommand{\BXgbAccHalf}{0.844}

\newcommand{\BXgbSpecHalf}{0.544}
\newcommand{\BXgbAucSd}{0.011}
\newcommand{\BXgbThr}{0.82}

\newcommand{\SXgbSensF}{0.757}
\newcommand{\SXgbSensM}{0.836}

\newcommand{\SXgbSensGapP}{0.076}

\newcommand{\SXgbSpecF}{0.827}
\newcommand{\SXgbSpecM}{0.657}

\newcommand{\SXgbSpecGap}{\ensuremath{-}0.170}
\newcommand{\SXgbSpecGapP}{0.043}

\newcommand{\BLgbmAuc}{0.877}

\newcommand{\BLgbmBacc}{0.786}

\newcommand{\NmodelsSensHigherMen}{10}
\newcommand{\NmodelsSpecGapSig}{10}
\newcommand{\NmodelsAucLowerMen}{10}

\newcommand{\SpecGapAbsSmall}{0.17}
\newcommand{\SpecGapAbsLarge}{0.34}
\newcommand{\SensGapAbsSmall}{0.06}
\newcommand{\SensGapAbsLarge}{0.10}
\newcommand{\AucGapAbsSmall}{0.035}
\newcommand{\AucGapAbsLarge}{0.100}

\newcommand{\EodMin}{0.17}
\newcommand{\EodMax}{0.34}
\newcommand{\SpecMenMin}{0.47}
\newcommand{\SpecMenMax}{0.66}
\newcommand{\SpecWomenMin}{0.76}
\newcommand{\SpecWomenMax}{0.85}

\newcommand{\AucMin}{0.827}
\newcommand{\AucMax}{0.877}

\newcommand{\PwXgbDiff}{0.001}
\newcommand{\PwXgbP}{0.87}
\newcommand{\PwMinDiff}{0.017}
\newcommand{\PwMaxDiff}{0.050}

\newcommand{\MSzeroAuc}{0.877}
\newcommand{\MSzeroBacc}{0.784}
\newcommand{\MSzeroEod}{0.170}

\newcommand{\MSzeroSensM}{0.836}

\newcommand{\MSzeroSpecM}{0.657}

\newcommand{\MSoneEod}{0.185}

\newcommand{\MSoneSpecM}{0.661}

\newcommand{\MStwoAuc}{0.835}

\newcommand{\MStwoEod}{0.291}

\newcommand{\MStwoSpecM}{0.487}

\newcommand{\MStwoDEod}{+0.121}

\newcommand{\MStwoDEodP}{0.035}

\newcommand{\MStwogtEod}{0.122}

\newcommand{\MSthreeAuc}{0.876}
\newcommand{\MSthreeBacc}{0.784}
\newcommand{\MSthreeEod}{0.075}

\newcommand{\MSthreeSpecM}{0.735}

\newcommand{\MSthreeSpecGapP}{0.36}

\newcommand{\MSthreeDEod}{\ensuremath{-}0.095}
\newcommand{\MSthreeDEodLo}{\ensuremath{-}0.171}
\newcommand{\MSthreeDEodHi}{+0.016}

\newcommand{\MSthreebBacc}{0.777}
\newcommand{\MSthreebEod}{0.082}

\newcommand{\MSfouraBacc}{0.799}
\newcommand{\MSfouraEod}{0.167}

\newcommand{\MSfourbBacc}{0.794}
\newcommand{\MSfourbEod}{0.140}

\newcommand{\MSfiveBacc}{0.762}
\newcommand{\MSfiveEod}{0.290}

\newcommand{\MSfivebBacc}{0.756}
\newcommand{\MSfivebEod}{0.144}

\newcommand{\MSsixEod}{0.117}

\newcommand{\MSsixSensM}{0.709}

\newcommand{\MSsixSensGapP}{0.011}

\newcommand{\MSsixDBacc}{\ensuremath{-}0.013}

\newcommand{\MSsevenEod}{0.043}

\newcommand{\MSsevenSensM}{0.716}

\newcommand{\MSsevenDBacc}{\ensuremath{-}0.024}

\newcommand{\MechPooledHCM}{0.638}
\newcommand{\MechPooledHCF}{0.369}
\newcommand{\MechPooledHCAuc}{0.743}
\newcommand{\MechPooledHCP}{0.001}
\newcommand{\MechPooledPDM}{0.916}
\newcommand{\MechPooledPDF}{0.868}
\newcommand{\MechPooledPDAuc}{0.591}
\newcommand{\MechPooledPDP}{0.033}
\newcommand{\MechNormHCM}{0.564}
\newcommand{\MechNormHCF}{0.432}
\newcommand{\MechNormHCAuc}{0.637}

\newcommand{\CalRawFInt}{\ensuremath{-}0.40}
\newcommand{\CalRawFSlope}{0.67}

\newcommand{\CalRawFMeanPred}{0.700}
\newcommand{\CalRawFObs}{0.664}
\newcommand{\CalRawMInt}{\ensuremath{-}0.58}
\newcommand{\CalRawMSlope}{0.68}

\newcommand{\CalRawMMeanPred}{0.867}
\newcommand{\CalRawMObs}{0.823}
\newcommand{\CalRawAllInt}{\ensuremath{-}0.49}
\newcommand{\CalRawAllSlope}{0.67}
\newcommand{\CalRawAllIntLo}{\ensuremath{-}0.81}
\newcommand{\CalRawAllIntHi}{\ensuremath{-}0.18}

\newcommand{\CalPoolFInt}{\ensuremath{-}0.02}
\newcommand{\CalPoolFSlope}{1.13}

\newcommand{\CalPoolMInt}{+0.11}
\newcommand{\CalPoolMSlope}{1.11}

\newcommand{\CalSexFInt}{+0.03}
\newcommand{\CalSexFSlope}{1.04}

\newcommand{\CalSexMInt}{+0.08}
\newcommand{\CalSexMSlope}{1.10}

\newcommand{\TWithinFAuc}{0.867}

\newcommand{\TCrossFAuc}{0.842}
\newcommand{\TCrossFSens}{0.510}

\newcommand{\TWithinMAuc}{0.767}

\newcommand{\TCrossMAuc}{0.717}
\newcommand{\TCrossMSens}{0.899}
\newcommand{\TCrossMSpec}{0.343}

\newcommand{\CZeroF}{0.800}
\newcommand{\CZeroM}{0.784}

\newcommand{\CHalfAll}{0.812}

\newcommand{\CFullF}{0.830}
\newcommand{\CFullM}{0.714}

\newcommand{\CSlopeF}{+0.022}
\newcommand{\CSlopeFLo}{+0.002}
\newcommand{\CSlopeFHi}{+0.042}
\newcommand{\CSlopeM}{\ensuremath{-}0.078}
\newcommand{\CSlopeMLo}{\ensuremath{-}0.111}
\newcommand{\CSlopeMHi}{\ensuremath{-}0.045}
\newcommand{\CReps}{50}
\newcommand{\EffNdx}{435}

\newcommand{\EffNFonly}{326}
\newcommand{\EffNMonly}{16}
\newcommand{\EffNboth}{61}
\newcommand{\EffCorr}{0.67}

\newcommand{\EffMedAbsgF}{0.34}
\newcommand{\EffMedAbsgM}{0.28}
\newcommand{\EffNsexHCLarge}{119}

\newcommand{\EffNabsgFgtM}{458}
\newcommand{\EffMinQint}{0.30}
\newcommand{\EffNpintUncorr}{59}

\newcommand{\EffNfeat}{752}
\newcommand{\ProxyLrAuc}{0.946}

\newcommand{\ProxyXgbAuc}{0.962}

\newcommand{\ProxyTopAuc}{0.879}

\newcommand{\ShapNogueira}{0.71}
\newcommand{\ShapJaccard}{0.58}
\newcommand{\ShapEverSel}{144}
\newcommand{\ShapSelHalf}{44}
\newcommand{\ShapSelAll}{11}
\newcommand{\ShapRhoRep}{0.81}
\newcommand{\ShapTopOverlapRep}{80}
\newcommand{\ShapRhoFMPooled}{0.99}

\newcommand{\ShapDecWithinFRho}{0.55}
\newcommand{\ShapDecWithinMRho}{0.45}
\newcommand{\ShapDecCrossRho}{\ensuremath{-}0.32}
\newcommand{\ShapDecWithinFTop}{73}
\newcommand{\ShapDecWithinMTop}{71}
\newcommand{\ShapDecCrossTop}{21}

\newcommand{\ShapOrigSelFreq}{0.77}

\newcommand{\ShapOrigTopOverlap}{75}
\newcommand{\ShapNsigSex}{3}
\newcommand{\FamBaseAll}{3.1}

\newcommand{\FamBaseDecF}{0.6}
\newcommand{\FamBaseDecM}{6.2}

\newcommand{\FamMfccAll}{37.8}

\newcommand{\FamTqwtAll}{55.4}

\newcommand{\ShapTopA}{\texttt{std\_delta\_delta\_log\_energy}}
\newcommand{\ShapTopB}{\texttt{tqwt\_entropy\_log\_dec\_27}}
\newcommand{\ShapTopC}{\texttt{std\_6th\_delta\_delta}}
\newcommand{\EgTrainEod}{0.003}
\newcommand{\EgTestEod}{0.214}
\newcommand{\EgTrainAcc}{0.999}

\newcommand{\EgNfolds}{5}

%% file: sections/title.tex
\title{Gender-Aware Explainable AI for Parkinson's Disease Detection from Speech: A Speaker-Level Re-evaluation with Bias Mitigation}

\author{Parisa~Rostami and Aishwarya~Fursule%
\thanks{P.~Rostami and A.~Fursule are with the School of Computing,
Wichita State University, Wichita, KS 67260, USA (e-mail:
pxrostami1@shockers.wichita.edu; axfursule@shockers.wichita.edu).
Corresponding author: P.~Rostami.}%
\thanks{A preliminary version of this work, evaluated on a single
recording-level split, received the Best Paper Award at the Kansas Data
Science Consortium (KDSC) 2026. This article corrects its evaluation
protocol and substantially extends its analyses.}}

\markboth{Rostami and Fursule: Gender-aware explainable AI for Parkinson's disease detection from speech}%
{Rostami and Fursule: Gender-aware explainable AI for Parkinson's disease detection from speech}

\maketitle

\begin{abstract}
\input{sections/abstract}
\end{abstract}

\begin{IEEEkeywords}
Parkinson's disease, speech biomarkers, algorithmic fairness, sex and
gender differences, data leakage, explainable AI, SHAP, bias mitigation.
\end{IEEEkeywords}

%% file: sections/abstract.tex
Speech changes are an early sign of Parkinson's disease (PD), and acoustic
features of sustained vowels are widely used to detect it. An earlier
version of this work, which received a best paper award, reported 0.885
accuracy for XGBoost on the 252-speaker UCI dataset and less than one
percentage point of accuracy difference between women and men. That
evaluation split recordings rather than people, and \PctTestShared\% of the
test recordings came from speakers who were also in the training set. We
re-evaluate the study at the speaker level and extend it. Over 100 random
splits, the original pipeline averaged \SplitRecAccMean{} accuracy when
recordings were split and \SplitSpkAccMean{} when speakers were split, and
all ten model families we tested showed the same inflation. In nested
speaker-level cross-validation, XGBoost and LightGBM performed best (AUC
\BXgbAuc, 95\% CI \BXgbAucLo--\BXgbAucHi). In all ten families, healthy men
were more often classified as having PD than healthy women (XGBoost
specificity \SXgbSpecM{} against \SXgbSpecF), and PD was more often missed in
women. The features predict sex with an AUC of \ProxyXgbAuc, and healthy
men received higher PD scores than healthy women. Of eleven gender-aware
and mitigation strategies, sex-conditional feature standardisation reduced
the equalized-odds difference from \MSzeroEod{} to \MSthreeEod{} without loss
of AUC or balanced accuracy, although with 23 healthy men this reduction is
statistically uncertain; post-processing equalised error rates further but
lowered men's sensitivity. Out-of-fold SHAP attributions relied stably on
energy-dynamics, MFCC and TQWT features. Code, folds and predictions are
released.

%% file: sections/introduction.tex
% ===========================================================================
\section{Introduction}
\label{sec:intro}
% ===========================================================================

\IEEEPARstart{P}{arkinson's} disease (\PD) affected about 6.1 million people
worldwide in 2016, more than twice the number in 1990~\cite{gbd2018parkinson}.
Its diagnosis is clinical and rests on motor signs~\cite{postuma2015mds}.
Speech is cheap to record without touching the patient, most patients
develop hypokinetic dysarthria~\cite{logemann1978frequency}, and voice
changes are measurable even in early, untreated
patients~\cite{rusz2011quantitative}. Acoustic features of sustained vowels,
combined with machine learning, have therefore become one of the most studied
routes to automated \PD{} screening~\cite{little2009suitability,tsanas2012novel,sakar2019comparative}.

Two problems limit what many of these studies can tell us. The first is
evaluation. Public \PD{} voice datasets contain several recordings per person,
and when recordings rather than people are split into training and test sets,
the same voice appears on both sides. On the most widely used of these
datasets, the 252-speaker UCI dataset of Sakar
\textit{et al.}~\cite{sakar2019comparative}, published accuracies run from
about 0.86 when speakers are kept apart to above 0.95 when they are not
(\cref{tab:literature}). The second is fairness. \PD{} is more common in
men~\cite{gbd2018parkinson,wooten2004male}, datasets inherit the imbalance,
and men's and women's voices differ in ways that acoustic features capture
easily. A classifier can therefore make different errors for women and men,
or use sex as a shortcut, a concern raised for clinical machine learning in
general~\cite{rajkomar2018ensuring,obermeyer2019dissecting,chen2023algorithmic};
for speech-based \PD{} detection such effects have only recently begun to be
examined~\cite{briscoe2026interpretable,twala2026evaluation}.

Our own earlier study~\cite{rostami2026kdsc} shows both problems. It trained
tree ensembles on the UCI dataset with one 70/30 split of the recordings,
reported an XGBoost accuracy of 0.885, and concluded that the model treated
women and men alike because their accuracies differed by less than one
percentage point. In that split, \PctTestShared\% of the test recordings came
from speakers who also had recordings in the training set, and, as we show
below, the equal accuracies hid opposite errors in the two groups.

This paper is the corrected and extended version of that study. It keeps the
original questions (how well \PD{} can be detected from these speech
features, whether performance differs by gender, and what drives the
predictions) and answers them with a speaker-level protocol and a wider set
of analyses. Our contributions are:
\begin{itemize}
\item A controlled comparison of recording-level and speaker-level
evaluation on this dataset with identical pipelines. Over 100 random splits,
the original pipeline averaged \SplitRecAccMean{} accuracy when recordings
were split, matching the published 0.885, and \SplitSpkAccMean{} when
speakers were split; the gap appeared in all ten model families we tested.
\item A nested, speaker-level benchmark of ten model families with
speaker-bootstrap confidence intervals. XGBoost and LightGBM performed best and could not be
told apart (AUC \BXgbAuc, 95\% CI \BXgbAucLo--\BXgbAucHi, for XGBoost); all
other families were significantly worse, though by small margins.
\item A gender audit with error-rate fairness criteria, permutation tests and
calibration. In all ten families, healthy men were misclassified as \PD{}
more often than healthy women (specificity gap \SpecGapAbsSmall--\SpecGapAbsLarge,
significant for \NmodelsSpecGapSig{} families), while \PD{} was missed more
often in women.
\item A comparison of eleven gender-aware and bias-mitigation strategies,
from sex-conditional feature normalisation and reweighing to
fairness-constrained training and post-processing, together with cross-sex
transfer and training-composition experiments. Sex-conditional
standardisation reduced the equalized-odds difference from \MSzeroEod{} to
\MSthreeEod{} at no cost in AUC or balanced accuracy, although with 23
healthy men the reduction is statistically uncertain.
\item An explainability analysis based on out-of-fold SHAP values, with
selection and attribution stability, sex-stratified attributions and
model-free acoustic effect sizes.
\end{itemize}
All code, fold assignments and out-of-fold predictions are released so
that every number in the paper can be regenerated.

%% file: sections/related.tex
% ===========================================================================
\section{Related Work}
\label{sec:related}
% ===========================================================================

\subsection{Speech-based detection of Parkinson's disease}
Sustained phonation is the most common speech task in this literature
because it is easy to record and does not depend on language. Little
\textit{et al.}~\cite{little2009suitability} showed that dysphonia measures
such as recurrence period density entropy (RPDE), detrended fluctuation
analysis (DFA) and pitch period entropy (PPE) separate people with \PD{}
from controls, and Tsanas \textit{et al.}~\cite{tsanas2012novel} extended
the feature set with signal-processing algorithms that reached high
accuracy on the same small cohort. Sakar \textit{et al.} collected two
widely used Turkish datasets: one with several recording types per
speaker~\cite{sakar2013collection}, and the 252-speaker dataset studied
here, which added tunable Q-factor wavelet transform (TQWT)
features~\cite{selesnick2011tqwt,sakar2019comparative}. The dataset's
authors evaluated at the speaker level, with leave-one-subject-out
cross-validation, majority voting over the three recordings and feature
selection refitted inside each fold. Their best result was 0.86 accuracy,
0.84 F1 and 0.59 MCC with an RBF-kernel SVM on 50 mRMR-selected
features~\cite{sakar2019comparative}.

Later studies on this dataset fall into two groups that differ mainly in
how they split the data (\cref{tab:literature}). Studies that keep each
speaker on one side of every split report accuracies of roughly 0.78 to
0.88 and AUCs of roughly 0.82 to 0.87, usually with modest
specificity~\cite{gunduz2019deep,yang2025optimizing,kumar2025complexity,briscoe2026interpretable,twala2026evaluation,howlader2026classification}.
Studies that split the 756 recordings directly, or do not say how they
split, report 92--99\%~\cite{tuncer2019novel,demir2022simple,solana2021analysis,meral2025finetuned,qadir2025enhancing}.
One study gives a direct hint of the cause: accuracy fell from 95.4\% to
91.7\% when only one recording per speaker was kept~\cite{demir2022simple}.

\begin{table}[!t]
\centering
\caption{Selected published results on the UCI dataset, grouped by the
unit used to separate training and test data. Values as reported by the
authors; they are not directly comparable across rows.}
\label{tab:literature}
\footnotesize
\begin{tabular}{@{}p{2.55cm}p{2.25cm}p{2.7cm}@{}}
\toprule
Study & Protocol & Reported result \\
\midrule
\multicolumn{3}{@{}l}{\textit{Speaker-level evaluation}}\\
Sakar 2019~\cite{sakar2019comparative} & LOSO, vote & Acc 0.86, MCC 0.59 \\
Gunduz 2019~\cite{gunduz2019deep} & leave-one-person-out & Acc 0.845 (CNN) \\
Yang 2025~\cite{yang2025optimizing} & grouped 70/30 & Acc 0.88 (XGBoost) \\
Kumar 2025~\cite{kumar2025complexity} & grouped 5-fold & Acc 0.86, MCC 0.58 \\
Briscoe 2026~\cite{briscoe2026interpretable} & nested grouped CV & Acc 0.85, BAcc 0.77 \\
Twala 2026~\cite{twala2026evaluation} & 252 speaker rows & AUC 0.85 (LR) \\
\midrule
\multicolumn{3}{@{}l}{\textit{Recording-level or unreported splitting}}\\
Solana-Lavalle 2021~\cite{solana2021analysis} & 10-fold, rows & Acc 0.94--0.96 \\
Demir 2022~\cite{demir2022simple} & 10-fold, rows & Acc 0.954 \\
Meral 2025~\cite{meral2025finetuned} & stratified 70/30 & Acc 0.92 \\
Qadir 2025~\cite{qadir2025enhancing} & not stated & Acc 0.964 \\
\bottomrule
\end{tabular}
\end{table}

\subsection{Speaker identity leakage}
When a dataset holds several records per person, a record-wise split lets
a model score well by recognising people rather than disease. Saeb
\textit{et al.}~\cite{saeb2017need} found that 28 of 62 reviewed
digital-health studies used record-wise cross-validation and that their
median reported error was less than half that of subject-wise studies.
Little \textit{et al.}~\cite{little2017using} added caveats: subject-wise
estimates can have high variance, and they do not remove other confounds
such as age. Chaibub Neto \textit{et al.}~\cite{chaibubneto2019detecting}
proposed a permutation test that isolates identity confounding and found
an identity-only null AUC near 0.95 on smartphone voice recordings. On
\PD{} voice data, record-wise validation has given higher accuracies than
subject-wise validation for mPower~\cite{tougui2021impact} and for
Spanish and Italian corpora~\cite{ozbolt2022things}. Kapoor and
Narayanan~\cite{kapoor2023leakage} list non-independence between training
and test data among the leakage types behind a reproducibility problem
that spans many fields. As far as we know, no study has compared the two
protocols with an identical pipeline on the 252-speaker dataset, even
though most of the highest published numbers come from recording-level
splits.

\subsection{Sex, gender and Parkinsonian speech}
\PD{} is more common in men; the age-standardised male-to-female
prevalence ratio was 1.40 in the Global Burden of Disease
study~\cite{gbd2018parkinson} and pooled incidence studies give a relative
risk of about 1.5~\cite{wooten2004male}. Women tend to have later onset and
more often a tremor-dominant presentation~\cite{haaxma2007gender,cerri2019parkinson}.
Hypokinetic dysarthria affects most patients during the disease
course~\cite{logemann1978frequency,rusz2011quantitative}, and several
studies report sex-specific acoustic changes, for example a raised
speaking fundamental frequency only in men~\cite{holmes2000voice,skodda2011gender}.
A study of 100 de novo patients and 100 matched controls, however, found
no gender-specific speech dysfunction, while the detection AUC was 0.86
in men and 0.93 in women~\cite{rusz2022speech}. A French cohort showed the
opposite direction, with prosodic changes more pronounced in
men~\cite{jeancolas2022voice}.

Machine-learning work on this question is recent. On the present dataset,
Briscoe \textit{et al.}~\cite{briscoe2026interpretable} used subject-level
nested cross-validation and found that models relied on MFCC features for
women and on TQWT and baseline features for men, with low specificity
for men. Twala~\cite{twala2026evaluation} reported specificity gaps of
13--40 percentage points between groups whose accuracies differed by less
than eight points, and a preprint by Howlader \textit{et
al.}~\cite{howlader2026classification} found that the features predict sex
with an AUROC of 0.96. Across other corpora, Akhaddar \textit{et
al.}~\cite{akhaddar2026sex} found that models trained on one sex did not
generalise to the other. These studies report per-group metrics, but none
of them, to our knowledge, reports group-fairness criteria such as
equalized odds with tests of the gaps, or compares bias-mitigation
methods.

\subsection{Fairness in medical machine learning}
Group fairness criteria for classification include demographic parity,
equal opportunity, which asks for equal true-positive rates, and
equalized odds, which also asks for equal false-positive
rates~\cite{hardt2016equality}. When base rates differ between groups,
calibration within groups and equal error rates cannot in general be
satisfied together~\cite{kleinberg2017inherent,chouldechova2017fair}.
Mitigation methods act before training, for example by
reweighing~\cite{kamiran2012preprocessing}; during training, for example
through the reductions approach~\cite{agarwal2018reductions} or decoupled
group-specific classifiers~\cite{dwork2018decoupled}; or after training,
through group-specific thresholds~\cite{hardt2016equality}. In medical
imaging, gender imbalance in the training data lowered performance for
the under-represented group~\cite{larrazabal2020gender}, and chest X-ray
classifiers underdiagnosed several groups, including female
patients~\cite{seyyedkalantari2021underdiagnosis}. Benchmarks of
mitigation methods in clinical prediction and imaging often find that
fairness constraints lower performance within groups instead of lifting
the worst-served one~\cite{pfohl2021empirical,zhang2022improving}. Removing the sensitive
attribute is not enough when other features encode
it~\cite{hardt2016equality,kamiran2012preprocessing}, and speech carries
strong cues to the speaker's sex.

\subsection{Explainability and its reliability}
SHAP attributes a prediction to features using Shapley
values~\cite{lundberg2017unified}, and TreeSHAP computes them exactly for
tree ensembles~\cite{lundberg2020local}. Post-hoc explanations describe how
a model uses its inputs, and they can mislead when read in clinical
settings as statements about the disease~\cite{ghassemi2021false}. Attributions are also
sensitive to correlated features~\cite{aas2021explaining}, and the
features selected from high-dimensional data can change from one
resample to the next~\cite{nogueira2018stability}. In \PD{} speech,
explanations are usually computed on a single model and split; the
original version of this study did the same~\cite{rostami2026kdsc}. We
compute attributions out of fold, measure their stability and compare
them between sexes.

%% file: sections/materials.tex
% ===========================================================================
\section{Materials}
\label{sec:materials}
% ===========================================================================

\subsection{Dataset}
We use the Parkinson's Disease Classification dataset released by Sakar
\textit{et al.}~\cite{sakar2019comparative} through the UCI Machine Learning
Repository (dataset 470). It contains 252 speakers: 188 people with \PD{}
(107 men, 81 women; aged 33--87 years, mean $65.1\pm10.9$) and 64 healthy
controls (\HC{}; 23 men, 41 women; aged 41--82 years, mean $61.1\pm8.9$),
recorded at the Department of Neurology of the Cerrahpa\c{s}a Faculty of
Medicine, Istanbul University. Each speaker produced three sustained
phonations of the vowel /a/, recorded at 44.1~kHz, giving 756
recordings. The released file contains no raw audio. Every recording is
described by 752 acoustic features plus a speaker identifier, a binary
\texttt{gender} attribute and the diagnostic label. The copy we analyse is
byte-identical (SHA-256 \texttt{9495d110\ldots f699b8ab}) to a copy obtained
directly from the repository, and it has no missing values.

\Cref{tab:cohort} shows the cohort by sex and diagnosis. The prevalence of
\PD{} differs by sex: 66.4\% of the women and 82.3\% of the men are
patients. The smallest cell, healthy men, has only 23 speakers, so any
estimate of specificity for men rests on 23 people, and a single
misclassified control moves it by more than four percentage points.

\begin{table}[!t]
\centering
\caption{Cohort and feature families of the UCI Parkinson's Disease
Classification dataset~\cite{sakar2019comparative}.}
\label{tab:cohort}
\begin{threeparttable}
\begin{tabular}{@{}lrrrr@{}}
\toprule
 & \multicolumn{2}{c}{Speakers (recordings)} & & \\
\cmidrule(lr){2-3}
Group & \multicolumn{1}{c}{\PD} & \multicolumn{1}{c}{\HC} & Total & \PD{} share \\
\midrule
Women & 81 (243) & 41 (123) & 122 (366) & 66.4\% \\
Men   & 107 (321) & 23 (69) & 130 (390) & 82.3\% \\
All   & 188 (564) & 64 (192) & 252 (756) & 74.6\% \\
\midrule
\multicolumn{5}{@{}l}{\textit{Feature family (number of features)}}\\
\multicolumn{5}{@{}p{0.95\columnwidth}@{}}{\footnotesize
Baseline (21): jitter and shimmer variants, harmonicity, RPDE, DFA, PPE;
time-frequency (11): intensity, formant frequencies and bandwidths;
vocal fold (22): glottal quotient, GNE, VFER, EMD-based measures;
MFCC (84): mean and SD of log-energy, MFCC$_{0\text{--}12}$ and their
$\Delta$, $\Delta\Delta$; wavelet (182): energy, entropy and TKEO of
wavelet coefficients; TQWT (432): 12 statistics of 36 tunable-Q wavelet
sub-bands.}\\
\bottomrule
\end{tabular}
\end{threeparttable}
\end{table}

\subsection{Sex and gender terminology}
The dataset calls its binary attribute \emph{gender} and does not document how
it was recorded. Most of the acoustic differences between men's and women's
voices come from anatomy (vocal fold length and mass, vocal tract length), so
when we discuss voice physiology we speak of \emph{sex}. When we refer to the
dataset variable, the fairness audit, or the title of our earlier work we keep
\emph{gender}. Following the SAGER guidelines~\cite{heidari2016sager}, we
note that the data cannot separate biological sex from gender identity or
gendered speaking behaviour, and that the binary coding excludes people who
do not fit it.

%% file: sections/methods.tex
% ===========================================================================
\section{Methods}
\label{sec:methods}
% ===========================================================================

\begin{figure*}[!t]
\centering
\input{figures/overview_tikz}
\caption{Study design. The unit of splitting is the speaker. Every learned step (feature selection, hyperparameter choice, decision
threshold, mitigation) is fitted inside the outer training folds; the
held-out speakers are touched only once, for scoring. Recording-level
splitting is evaluated only to measure how much it inflates performance.}
\label{fig:overview}
\end{figure*}
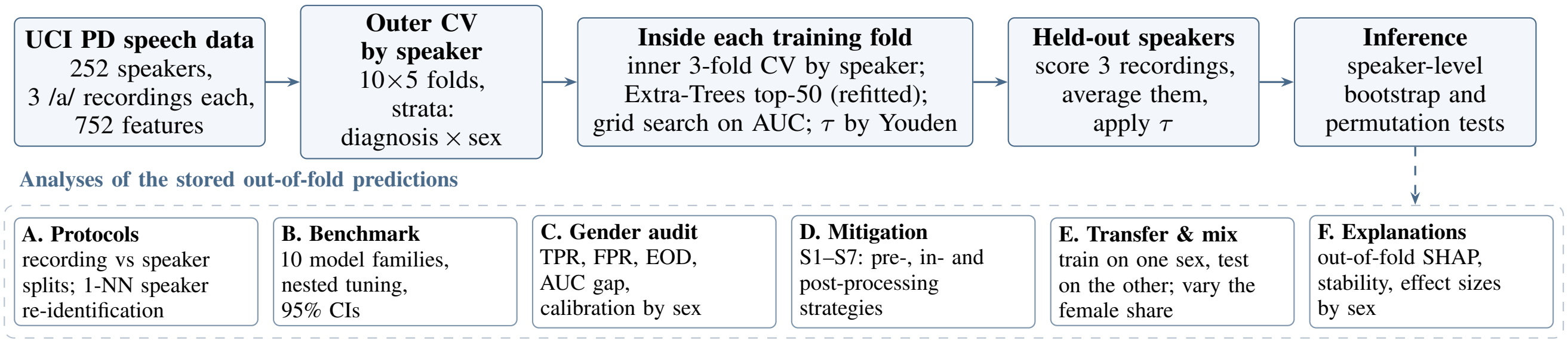

\Cref{fig:overview} summarises the study. All code is written in Python and
every number in this paper is regenerated from stored out-of-fold
predictions by the released scripts.

\subsection{Notation}
Speaker $i\in\{1,\dots,n\}$, $n=252$, has three recordings with feature
vectors $\mathbf{x}_{i1},\mathbf{x}_{i2},\mathbf{x}_{i3}\in\mathbb{R}^{752}$,
a label $y_i\in\{0,1\}$ (1 = \PD) and a recorded sex $a_i\in\{\mathrm{F},\mathrm{M}\}$.
A classifier $f$ returns a recording score $f(\mathbf{x}_{ij})\in[0,1]$, and the
speaker score is the mean over the three recordings,
\begin{equation}
s_i=\tfrac{1}{3}\textstyle\sum_{j=1}^{3} f(\mathbf{x}_{ij}),\qquad
\hat{y}_i=\mathbb{1}[\,s_i\ge\tau\,],
\label{eq:speaker}
\end{equation}
where $\tau$ is a decision threshold. The speaker is the clinical unit of
decision, so speaker-level metrics are our primary results; recording-level
metrics are reported where earlier studies used them.

\subsection{Evaluation protocols}
\label{sec:protocols}
\emph{Speaker-level protocol (primary).} Speakers are split by repeated
stratified 5-fold cross-validation with 10 repeats (50 outer folds), with
strata defined by diagnosis $\times$ sex so that every fold keeps the four
cells of \cref{tab:cohort} in proportion. All three recordings of a speaker
fall in the same fold.

\emph{Recording-level protocol (for comparison only).} The 756 recordings are
split as if they were independent, which is what the original study and many
others did~\cite{rostami2026kdsc,demir2022simple,solana2021analysis,meral2025finetuned}. Recordings of the same speaker can then
land in both the training and the test set.

We compare the two protocols in three ways: (i)~the exact 70/30 split of the
original study (random seed 42, stratified by class and sex); (ii)~100 random
70/30 splits under each protocol, using the original pipeline (Extra-Trees
top-50 selection followed by random forest, gradient boosting or XGBoost with
the original settings and a 0.5 threshold); and (iii)~10$\times$5-fold
cross-validation under each protocol for all ten model families with fixed
settings. To show why recording-level splits leak, we also measure how often
the nearest neighbour of a recording (Euclidean distance on standardised
features) is another recording of the same speaker.

\subsection{Learning pipeline}
\label{sec:pipeline}
Inside each outer training set, an Extra-Trees classifier (500 trees, as in
the original study) ranks the 752 features by impurity importance and the 50
highest-ranked features are kept. The ranking is refitted for every training
set, including every inner training set, so held-out speakers never influence
which features are selected~\cite{ambroise2002selection}. The recorded sex is
not an input unless a strategy says so.

We compare ten model families: logistic regression (LR), SVM with an RBF
kernel, $k$-nearest neighbours, a one-hidden-layer multilayer perceptron
(MLP), random forest (RF), extra trees (ET), gradient boosting (GB),
XGBoost~\cite{chen2016xgboost}, LightGBM~\cite{ke2017lightgbm} and
CatBoost~\cite{prokhorenkova2018catboost}. Each family has a small grid of two
or three settings (\cref{tab:grids} in the Appendix). Inside every outer
training set, a stratified 3-fold speaker-level inner cross-validation picks
the setting with the highest inner speaker-level AUC. The inner out-of-fold
speaker scores of that setting also fix the threshold $\tau$ at the point that
maximises Youden's $J=\text{sensitivity}+\text{specificity}-1$~\cite{youden1950index}. The model is
then refitted on the full outer training set and scores the held-out speakers.

\subsection{Performance and fairness metrics}
\label{sec:metrics}
We report the area under the ROC curve (AUC), balanced accuracy (BAcc),
sensitivity (true-positive rate, TPR), specificity (true-negative rate, TNR),
positive and negative predictive values, F1, the Matthews correlation
coefficient (MCC)~\cite{chicco2020mcc}, the Brier score and the expected
calibration error (ECE, ten equal-width bins)~\cite{guo2017calibration}.
Accuracy is reported only for comparison with earlier work because it
depends on the prevalence, which differs by sex.

For the gender audit, every metric is computed separately for women and men
and summarised by the gap $\Delta=\text{metric}_{\mathrm{M}}-\text{metric}_{\mathrm{F}}$.
We focus on error-rate criteria: equal opportunity
($\Delta\mathrm{TPR}$), the false-positive gap ($\Delta\mathrm{FPR}$) and the
equalized-odds difference~\cite{hardt2016equality}
\begin{equation}
\mathrm{EOD}=\max\bigl(|\mathrm{TPR}_{\mathrm{M}}-\mathrm{TPR}_{\mathrm{F}}|,\;
|\mathrm{FPR}_{\mathrm{M}}-\mathrm{FPR}_{\mathrm{F}}|\bigr),
\label{eq:eod}
\end{equation}
together with the AUC gap and calibration by sex. Demographic parity is not
a sensible target here: because the prevalence of \PD{} differs between women
and men (\cref{tab:cohort}), a perfect classifier would flag a larger share
of men. When base rates differ, calibration within groups and equal error
rates cannot in general hold at the same
time~\cite{kleinberg2017inherent,chouldechova2017fair}, which is why we
report both families of criteria.

\subsection{Statistical inference}
\label{sec:stats}
Point estimates are averaged over the 10 cross-validation repeats, so they do
not depend on one random partition. Uncertainty is estimated with a
stratified speaker-level bootstrap~\cite{efron1993introduction} (2000 resamples): speakers are resampled
with replacement inside each diagnosis $\times$ sex cell, all repeats are
scored on the same resample, and the repeat-averaged metric is recorded.
Resampling speakers rather than recordings respects the nesting of
recordings within people, and averaging over repeats addresses the large
variance of cross-validation estimates in small samples~\cite{varoquaux2018cross}. We report percentile 95\% confidence intervals
(CIs).

Sex gaps are tested with a permutation test (5000 permutations) that
shuffles the sex labels among speakers \emph{within} each diagnostic class.
This keeps the number of women and men per class, and therefore the
sex-specific prevalence, fixed under the null hypothesis of no association
between sex and the model's errors. Strategies are compared with the
reference model by paired bootstrap on identical resamples, and the
resulting $p$-values for balanced accuracy are adjusted with Holm's method.
The study has one cohort and a small healthy-male group, so we read
$p$-values as a guide to how surprising a gap is, not as a decision rule.

\subsection{Gender-aware modelling and bias mitigation}
\label{sec:mitigation}
All strategies use XGBoost, the best model of the original study, with the
same outer folds, inner folds, grid and Extra-Trees selection as the
reference model, which we call S0 (pooled and sex-blind). They differ in
where gender information enters the pipeline.

\emph{S1: sex as a feature.} The recorded sex is appended to the 50
selected features.

\emph{S2: decoupled models.} Separate models are trained for women and for
men, each with its own feature selection, inner tuning and inner
out-of-fold scores~\cite{dwork2018decoupled}. A speaker is scored by the
model for their recorded sex. S2 uses one pooled threshold; S2+GT uses one
threshold per sex.

\emph{S3: sex-conditional standardisation.} Each feature is centred on its
median and scaled by its interquartile range computed separately for women
and men in the training set, a feature-level analogue of the speaker
normalisation used in speech processing, such as vocal-tract length
normalisation~\cite{lee1998frequency}. Selection and training
then use the normalised features.

\emph{S3b: standardisation to same-sex controls.} As S3, but the median
and interquartile range come from the healthy controls of the same sex in
the training set only. This mirrors sex-specific reference ranges in
laboratory medicine: each feature is expressed relative to healthy voices
of the same sex. Unlike S3, it does not mix patients into the reference,
so differences in prevalence between the sexes do not leak into the
normalisation.

\emph{S4a: reweighing.} Training recordings receive the weights of Kamiran
and Calders~\cite{kamiran2012preprocessing},
$w(a,y)=P(a)\,P(y)/P(a,y)$, which make sex and diagnosis statistically
independent in the weighted training data.

\emph{S4b: group-balanced weights.} Each sex $\times$ diagnosis cell receives
the same total weight, $w(a,y)=N/(4N_{a,y})$, which also removes the class
imbalance.

\emph{S5: exponentiated-gradient reduction.} The reductions approach of
Agarwal \textit{et al.}~\cite{agarwal2018reductions} searches over randomised
mixtures of XGBoost models (maximum depth 3) for the one with the lowest
cost-weighted error subject to equalized-odds constraints,
\begin{equation}
\begin{aligned}
&\min_{Q}\;\tfrac{1}{2}\,\mathrm{FPR}(Q)+\tfrac{1}{2}\,\mathrm{FNR}(Q)\\
&\;\text{s.t.}\;\bigl|P(\hat{y}{=}1\mid y,a)-P(\hat{y}{=}1\mid y)\bigr|\le\epsilon ,
\end{aligned}
\label{eq:eg}
\end{equation}
for all $y$ and $a$, with $\epsilon=0.02$. The costs make the unconstrained
objective equal to $1-\text{BAcc}$, so S5 is compared on the same footing as
the Youden-thresholded models. We use the Fairlearn
implementation~\cite{weerts2023fairlearn} and score speakers with the
expected prediction of the mixture. S5b repeats the reduction with a
standardised logistic regression ($C=0.1$) as the base learner, which cannot
fit its training recordings as closely as boosted trees.

\emph{S6: sex-specific thresholds.} The S0 scores are kept and a separate
Youden threshold is chosen for women and for men on the inner out-of-fold
scores.

\emph{S7: equalized-odds post-processing.} The method of Hardt
\textit{et al.}~\cite{hardt2016equality} finds sex-specific, possibly
randomised, thresholds that maximise balanced accuracy subject to equal TPR
and FPR across sexes. It is fitted on the inner out-of-fold speaker scores
of S0 and applied unchanged to the held-out speakers.

Calibration by sex~\cite{vancalster2019calibration} is examined before and after Platt
scaling~\cite{platt1999probabilistic} fitted on the inner out-of-fold
scores, either pooled or separately per sex.

\subsection{Cross-sex transfer and training composition}
\label{sec:transfer}
To see how much of what the model learns is specific to one sex, we train
on all speakers of one sex and test on all speakers of the other (XGBoost,
maximum depth 3, ten seeds). The threshold is the Youden point of 3-fold
out-of-fold scores in the source sex. The reference is 10$\times$5-fold
speaker-level cross-validation within the target sex.

To see how the sex mix of the training data affects each sex, we repeat the
following 50 times: hold out 25\% of the speakers (stratified by diagnosis
$\times$ sex), then draw from the remaining pool a training set of fixed size
(16 \HC{} and 60 \PD{} speakers) in which women make up 0, 25, 50, 75 or
100\% of each diagnostic group, and measure the AUC separately on the
held-out women and men. The design follows studies of gender imbalance in
medical imaging~\cite{larrazabal2020gender}. Holding the size fixed
separates the effect of composition from the effect of sample size.

\subsection{Acoustic effect sizes and the sex proxy}
\label{sec:effects}
For each feature we average the three recordings of each speaker and compute
Hedges' $g$ for \PD{} versus \HC{} separately in women and in men, with
approximate 95\% CIs~\cite{lakens2013effect}. To test whether the \PD{}
effect differs by sex we apply a rank-based inverse-normal transform to the
feature and fit $z=\beta_0+\beta_1 y+\beta_2 a+\beta_3\,y a+\varepsilon$ by
ordinary least squares with HC3 standard errors. The interaction
coefficient $\beta_3$ is tested for every feature and the $p$-values are
corrected with the Benjamini--Hochberg procedure~\cite{benjamini1995fdr}.
We also ask how well the recorded sex can be predicted from the same
features, using the same speaker-level cross-validation. A high value means
that leaving the \texttt{gender} column out of the model does not make the
model blind to sex.

\subsection{Explainability}
\label{sec:xai}
We compute TreeSHAP values~\cite{lundberg2017unified,lundberg2020local} for
the reference XGBoost model and for the decoupled models. Each recording is
explained only by the outer-fold model that did not see it during training,
so every attribution is out-of-fold. Global importance is the mean absolute
SHAP value on the log-odds scale. Because the 50 selected features change
from fold to fold, we measure selection stability with the index of Nogueira
\textit{et al.}~\cite{nogueira2018stability} and the mean pairwise Jaccard
similarity of the 50 selected sets, and attribution stability with the
Spearman correlation of importance vectors between repeats.

For the gender analysis we compare mean absolute SHAP values on women's and
men's recordings and test the differences with the within-diagnosis
permutation test above (Benjamini--Hochberg over the 30 most important
features). We also aggregate importance by feature family (\cref{tab:cohort})
and compare family shares between sexes. SHAP values describe the model, not
the disease, and correlated features share credit in ways that depend on the
model~\cite{aas2021explaining}; we therefore read them alongside the
model-free effect sizes of \cref{sec:effects}.

\subsection{Implementation}
Experiments ran on a two-core CPU machine with Python~3.13,
scikit-learn~1.9.1, XGBoost~3.4.1, LightGBM~4.7.0, CatBoost~1.2.10,
SHAP~0.54.1, Fairlearn~0.15.0 and statsmodels~0.15.0. Random seeds are fixed
throughout. The original single-split script was re-run unchanged apart from
file paths (\cref{app:repro}).

%% file: figures/overview_tikz.tex
\begin{tikzpicture}[
  font=\footnotesize,
  >={Stealth[length=4pt]},
  box/.style={draw=cedge, fill=cbox, rounded corners=2pt, align=center, inner sep=2.5pt,
              text width=#1, minimum height=1.42cm},
  box/.default=2.4cm,
  ana/.style={draw=cedge!70, fill=white, rounded corners=2pt, align=left, inner sep=2.5pt,
              text width=2.52cm, minimum height=1.12cm, font=\scriptsize},
  lab/.style={font=\scriptsize\bfseries, text=cedge},
  arr/.style={->, draw=cedge, line width=0.6pt}
]
% ---- top row: the leakage-free pipeline
\node[box=2.6cm] (data) {\textbf{UCI PD speech data}\\252 speakers,\\3 /a/ recordings each,\\752 features};
\node[box=2.5cm, right=0.38cm of data] (outer) {\textbf{Outer CV by speaker}\\10$\times$5 folds,\\strata: diagnosis\,$\times$\,sex};
\node[box=4.2cm, right=0.38cm of outer] (inner) {\textbf{Inside each training fold}\\inner 3-fold CV by speaker;\\Extra-Trees top-50 (refitted);\\grid search on AUC; $\tau$ by Youden};
\node[box=2.6cm, right=0.38cm of inner] (score) {\textbf{Held-out speakers}\\score 3 recordings,\\average them,\\apply $\tau$};
\node[box=2.5cm, right=0.38cm of score] (stats) {\textbf{Inference}\\speaker-level\\bootstrap and\\permutation tests};
\draw[arr] (data) -- (outer);
\draw[arr] (outer) -- (inner);
\draw[arr] (inner) -- (score);
\draw[arr] (score) -- (stats);
% ---- bottom row: analyses
\node[ana, below=0.78cm of data.south west, anchor=north west] (a1) {\textbf{A. Protocols}\\recording vs speaker\\splits; 1-NN speaker\\re-identification};
\node[ana, right=0.16cm of a1] (a2) {\textbf{B. Benchmark}\\10 model families,\\nested tuning,\\95\% CIs};
\node[ana, right=0.16cm of a2] (a3) {\textbf{C. Gender audit}\\TPR, FPR, EOD,\\AUC gap,\\calibration by sex};
\node[ana, right=0.16cm of a3] (a4) {\textbf{D. Mitigation}\\S1--S7: pre-, in- and\\post-processing\\strategies};
\node[ana, right=0.16cm of a4] (a5) {\textbf{E. Transfer \& mix}\\train on one sex, test\\on the other; vary the\\female share};
\node[ana, right=0.16cm of a5] (a6) {\textbf{F. Explanations}\\out-of-fold SHAP,\\stability, effect sizes\\by sex};
\begin{scope}[on background layer]
  \node[draw=cedge!40, dashed, rounded corners=3pt, fit=(a1)(a6), inner sep=3pt] (anabox) {};
\end{scope}
\draw[arr, dashed] (stats.south) -- (stats.south |- anabox.north);
\node[lab, anchor=south west] at ($(anabox.north west)+(0.05,0.03)$) {Analyses of the stored out-of-fold predictions};
\end{tikzpicture}

%% file: sections/results.tex
% ===========================================================================
\section{Results}
\label{sec:results}
% ===========================================================================

\subsection{Speaker identity leakage}
\label{sec:res-leakage}
In the 70/30 split of the original study, \NtestShared{} of the \NtestRec{}
test recordings (\PctTestShared\%) came from speakers who also contributed
recordings to the training set, and \NtestSpkShared{} of the \NtestSpk{} test
speakers (\PctTestSpkShared\%) had been partly seen during training. The
features make such speakers easy to recognise: for \ReidPct\% of the
recordings, the nearest other recording in the standardised 752-dimensional
feature space belongs to the same speaker, against \ReidChance\% expected by
chance.

\begin{figure*}[!t]
\centering
\includegraphics[width=\textwidth]{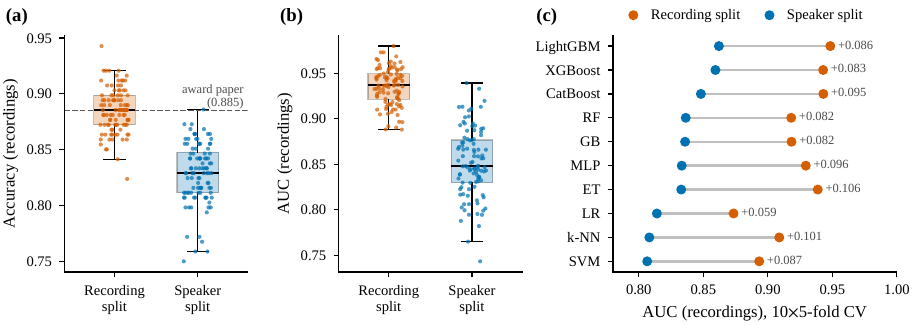}
\caption{Speaker identity leakage. (a,~b)~Accuracy and AUC of the original
XGBoost pipeline over 100 random 70/30 splits, splitting recordings (orange)
or speakers (blue); the dashed line marks the accuracy reported in the award
paper. (c)~Recording-level AUC under 10$\times$5-fold cross-validation for
ten model families under both protocols; numbers give the inflation.}
\label{fig:protocols}
\end{figure*}

\Cref{tab:protocols} and \cref{fig:protocols} show what this does to the
reported performance. Re-running the original script on the original split
gives XGBoost an accuracy of \ReRunXgbAcc{}, against 0.885 in the paper;
the difference comes from changes in the tree learners between library
versions, and it already shows how much a single split can move. Over 100
random 70/30 splits with the same pipeline, XGBoost averaged an accuracy of
\SplitRecAccMean{} when recordings were split and \SplitSpkAccMean{} when
speakers were split. The award paper's 0.885 was reached or exceeded in
\SplitRecFracAboveAward\% of the recording-level splits and in
\SplitSpkFracAboveAward\% of the speaker-level splits. Single splits are
also noisy: speaker-level accuracy ranged from \SplitSpkAccMin{} to
\SplitSpkAccMax{} across the 100 splits.

The inflation is not specific to one model. Under 10$\times$5-fold
cross-validation with fixed settings, splitting by recording raised the
recording-level AUC by \ProtoDaucMin{} to \ProtoDaucMax{} across the ten
model families and accuracy by \ProtoDaccMin{} to \ProtoDaccMax{}
(\cref{fig:protocols}c). Logistic regression gained least
(\ProtoDaucLr{} AUC). Flexible models that can fit single training
recordings gained most: \ProtoDaucEt{} for extra trees and \ProtoDaucKnn{}
for $k$-NN, whose predictions come from the most similar training
recordings, usually the same speaker's other recordings.

\begin{table}[!t]
\centering
\caption{Effect of the splitting unit on the original pipeline
(Extra-Trees top-50 selection, original settings, threshold 0.5).
Recording-level metrics, as in the award paper. Values for random splits
and cross-validation are means.}
\label{tab:protocols}
\footnotesize
\setlength{\tabcolsep}{2.4pt}
\begin{tabular}{@{}llcccc@{}}
\toprule
Model & Evaluation & Acc & AUC & Sens & Spec \\
\midrule
% --- table body (inlined) ---
\multirow{6}{*}{RF} & Award paper (reported) & 0.863 & 0.905 & 0.970 & 0.552\\
 & Same split, re-run & 0.868 & 0.916 & 0.982 & 0.534\\
 & 100 splits, by recording & 0.870 & 0.915 & 0.959 & 0.611\\
 & 100 splits, by speaker & 0.825 & 0.837 & 0.935 & 0.496\\
 & 10$\times$5 CV, by recording & 0.876 & 0.918 & 0.963 & 0.623\\
 & 10$\times$5 CV, by speaker & 0.823 & 0.836 & 0.936 & 0.493\\
\midrule
\multirow{6}{*}{GB} & Award paper (reported) & 0.868 & 0.909 & 0.976 & 0.552\\
 & Same split, re-run & 0.863 & 0.920 & 0.970 & 0.552\\
 & 100 splits, by recording & 0.871 & 0.915 & 0.948 & 0.645\\
 & 100 splits, by speaker & 0.821 & 0.834 & 0.921 & 0.520\\
 & 10$\times$5 CV, by recording & 0.874 & 0.918 & 0.950 & 0.651\\
 & 10$\times$5 CV, by speaker & 0.821 & 0.836 & 0.921 & 0.529\\
\midrule
\multirow{6}{*}{XGBoost} & Award paper (reported) & 0.885 & 0.917 & 0.982 & 0.603\\
 & Same split, re-run & 0.872 & 0.924 & 0.976 & 0.569\\
 & 100 splits, by recording & 0.885 & 0.935 & 0.957 & 0.674\\
 & 100 splits, by speaker & 0.829 & 0.852 & 0.930 & 0.525\\
 & 10$\times$5 CV, by recording & 0.892 & 0.943 & 0.960 & 0.693\\
 & 10$\times$5 CV, by speaker & 0.831 & 0.859 & 0.930 & 0.541\\
\bottomrule
\end{tabular}
\end{table}

\subsection{Speaker-level benchmark}
\label{sec:res-benchmark}
\begin{figure}[!t]
\centering
\includegraphics[width=\columnwidth]{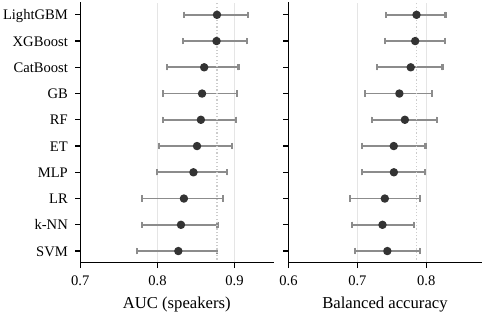}
\caption{Speaker-level AUC and balanced accuracy of the ten model families
(points: mean over 10 repeats; bars: 95\% speaker-bootstrap CI).}
\label{fig:benchmark}
\end{figure}

\Cref{tab:benchmark} and \cref{fig:benchmark} report the nested,
speaker-level results. The gradient-boosted ensembles performed best.
XGBoost reached an AUC of \BXgbAuc{} (95\% CI \BXgbAucLo--\BXgbAucHi) and a
balanced accuracy of \BXgbBacc{} (\BXgbBaccLo--\BXgbBaccHi), and LightGBM
was practically identical (AUC \BLgbmAuc, balanced accuracy \BLgbmBacc).
The AUCs of all ten families lay between \AucMin{} and \AucMax{}. Their
confidence intervals overlap, but paired bootstrap comparisons on identical
resamples are more sensitive: the two gradient-boosting libraries could not
be told apart (AUC difference \PwXgbDiff, $p=\PwXgbP$), whereas the other
eight families had significantly lower AUCs than the best model, by
\PwMinDiff{} to \PwMaxDiff. The variation between cross-validation repeats was small
(standard deviation of the XGBoost AUC across repeats \BXgbAucSd), so the
intervals mostly reflect the finite number of speakers, not the choice of
folds.

At the 0.5 threshold used by the original study, XGBoost classified
\BXgbAccHalf{} of the speakers correctly, close to the 0.86 of Sakar
\textit{et al.}~\cite{sakar2019comparative} under leave-one-subject-out
validation, but its specificity was only \BXgbSpecHalf{}. With 75\% of the
speakers being patients, a model that leans towards \PD{} looks accurate.
The Youden thresholds chosen in the inner folds (mean \BXgbThr{} for
XGBoost) gave up some sensitivity and raised the specificity to
\BXgbSpec{}. Scoring each recording on its own, without averaging over a
speaker's three recordings, lowered the XGBoost AUC from \BXgbAuc{} to
\BXgbRecAuc{}.

\begin{table*}[!t]
\centering
\caption{Speaker-level performance (10$\times$5-fold nested cross-validation;
mean over repeats, 95\% speaker-bootstrap CI). Thresholds were chosen by
Youden's $J$ on inner folds; the last column uses the 0.5 threshold of the
original study. $^{\ast}$AUC significantly lower than the best model
(paired bootstrap, $p<0.05$).}
\label{tab:benchmark}
\footnotesize
\begin{tabular}{@{}lccccccc@{}}
\toprule
Model & AUC & Balanced accuracy & Sensitivity & Specificity & MCC & Brier & Acc ($\tau=0.5$) \\
\midrule
% --- table body (inlined) ---
LightGBM & 0.877 [0.835, 0.917] & 0.786 [0.741, 0.828] & 0.79 [0.75, 0.83] & 0.78 [0.70, 0.85] & 0.522 & 0.120 & 0.847\\
XGBoost & 0.877 [0.833, 0.916] & 0.784 [0.741, 0.828] & 0.80 [0.76, 0.85] & 0.77 [0.69, 0.84] & 0.523 & 0.118 & 0.844\\
CatBoost & 0.861 [0.812, 0.905]$^{\ast}$ & 0.777 [0.729, 0.824] & 0.81 [0.76, 0.85] & 0.75 [0.66, 0.83] & 0.513 & 0.122 & 0.844\\
Gradient boosting & 0.858 [0.808, 0.904]$^{\ast}$ & 0.761 [0.711, 0.809] & 0.78 [0.73, 0.82] & 0.75 [0.66, 0.83] & 0.476 & 0.122 & 0.843\\
Random forest & 0.856 [0.807, 0.902]$^{\ast}$ & 0.769 [0.721, 0.815] & 0.81 [0.77, 0.86] & 0.72 [0.64, 0.80] & 0.502 & 0.122 & 0.840\\
Extra trees & 0.851 [0.802, 0.897]$^{\ast}$ & 0.753 [0.707, 0.799] & 0.82 [0.77, 0.86] & 0.69 [0.60, 0.77] & 0.478 & 0.123 & 0.838\\
MLP & 0.847 [0.799, 0.891]$^{\ast}$ & 0.753 [0.707, 0.799] & 0.83 [0.79, 0.87] & 0.67 [0.59, 0.76] & 0.485 & 0.127 & 0.829\\
Logistic regression & 0.834 [0.779, 0.885]$^{\ast}$ & 0.740 [0.689, 0.791] & 0.82 [0.77, 0.86] & 0.66 [0.56, 0.75] & 0.456 & 0.127 & 0.835\\
k-NN & 0.831 [0.780, 0.878]$^{\ast}$ & 0.736 [0.692, 0.782] & 0.77 [0.72, 0.81] & 0.70 [0.62, 0.78] & 0.434 & 0.131 & 0.830\\
SVM (RBF) & 0.827 [0.773, 0.878]$^{\ast}$ & 0.743 [0.697, 0.790] & 0.80 [0.75, 0.84] & 0.69 [0.60, 0.77] & 0.455 & 0.130 & 0.825\\
\bottomrule
\end{tabular}
\end{table*}

\subsection{Performance by sex}
\label{sec:res-sex}
\begin{figure*}[!t]
\centering
\includegraphics[width=\textwidth]{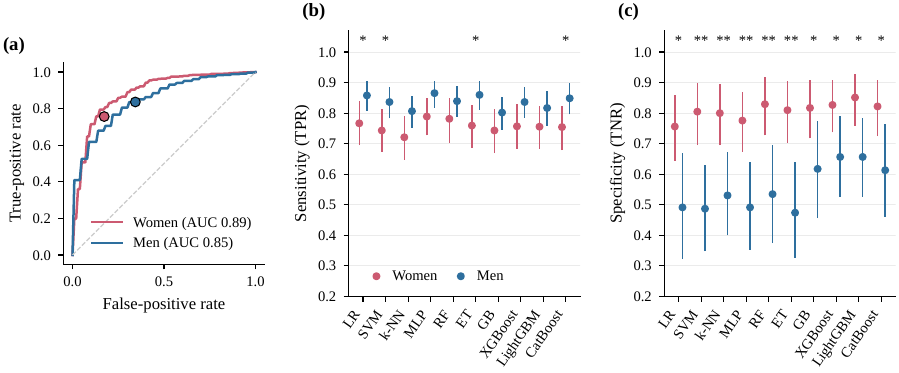}
\caption{Gender audit at the speaker level. (a)~Mean out-of-fold ROC curves
of XGBoost for women and men; dots mark the operating points chosen by the
inner Youden thresholds. (b,~c)~Sensitivity and specificity by sex for all
ten model families (95\% CI). $^{\ast}p<0.05$, $^{\ast\ast}p<0.01$,
permutation test of the gap.}
\label{fig:sex}
\end{figure*}

The audit shows a consistent pattern that the accuracy comparison of the
award paper could not reveal (\cref{tab:sex,fig:sex}). For all ten model
families, specificity was lower for men than for women, by \SpecGapAbsSmall{}
to \SpecGapAbsLarge{}, and the difference was significant in the
permutation test for \NmodelsSpecGapSig{} of them. Men's specificity ranged
from \SpecMenMin{} to \SpecMenMax{} across models, women's from
\SpecWomenMin{} to \SpecWomenMax. Sensitivity moved the other way: it was
higher for men in \NmodelsSensHigherMen{} of the ten models, by
\SensGapAbsSmall{} to \SensGapAbsLarge{}. Healthy men were thus more often
flagged as having \PD{}, and women with \PD{} were more often missed. The AUC was lower for men in \NmodelsAucLowerMen{} of the ten
models (by \AucGapAbsSmall{} to \AucGapAbsLarge{}), but none of these AUC
gaps was significant on its own, and the equalized-odds difference ranged
from \EodMin{} to \EodMax.

For XGBoost the specificity was \SXgbSpecF{} for women and \SXgbSpecM{} for
men (gap \SXgbSpecGap, permutation $p=\SXgbSpecGapP$), and the sensitivity
\SXgbSensF{} and \SXgbSensM{} ($p=\SXgbSensGapP$). The two errors pull the
accuracy of the two groups towards each other, which is why accuracy alone
suggested a fair model. The pattern also follows the prevalence: men are
82\% patients in this cohort, women 66\%, and a model that has learned a
male voice as weak evidence of \PD{} will produce exactly this mix of errors.
\Cref{sec:res-mech} tests that explanation.

\begin{table*}[!t]
\centering
\caption{Speaker-level performance by recorded sex (women / men) and sex
gaps. $\Delta$TPR $=$ TPR$_{\mathrm{M}}-$TPR$_{\mathrm{F}}$,
$\Delta$FPR $=$ FPR$_{\mathrm{M}}-$FPR$_{\mathrm{F}}$,
$\Delta$AUC $=$ AUC$_{\mathrm{M}}-$AUC$_{\mathrm{F}}$, with permutation
$p$-values (sex shuffled within diagnosis). EOD: equalized-odds difference.}
\label{tab:sex}
\footnotesize
\begin{tabular}{@{}lcccccccc@{}}
\toprule
Model & AUC & Sensitivity & Specificity & PPV & $\Delta$TPR ($p$) & $\Delta$FPR ($p$) & $\Delta$AUC ($p$) & EOD \\
\midrule
% --- table body (inlined) ---
Logistic regression & 0.854 / 0.787 & 0.77 / 0.86 & 0.76 / 0.49 & 0.86 / 0.89 & +0.09 (0.034) & +0.26 (0.013) & \ensuremath{-}0.068 (0.26) & 0.26\\
SVM (RBF) & 0.863 / 0.763 & 0.74 / 0.84 & 0.80 / 0.49 & 0.88 / 0.88 & +0.09 (0.038) & +0.32 ($<$0.001) & \ensuremath{-}0.100 (0.094) & 0.32\\
k-NN & 0.842 / 0.798 & 0.72 / 0.81 & 0.80 / 0.53 & 0.88 / 0.89 & +0.09 (0.066) & +0.27 (0.004) & \ensuremath{-}0.044 (0.42) & 0.27\\
MLP & 0.873 / 0.797 & 0.79 / 0.87 & 0.78 / 0.49 & 0.87 / 0.89 & +0.08 (0.055) & +0.28 (0.002) & \ensuremath{-}0.076 (0.15) & 0.28\\
Random forest & 0.874 / 0.814 & 0.78 / 0.84 & 0.83 / 0.53 & 0.90 / 0.89 & +0.06 (0.21) & +0.29 (0.002) & \ensuremath{-}0.060 (0.27) & 0.29\\
Extra trees & 0.870 / 0.814 & 0.76 / 0.86 & 0.81 / 0.47 & 0.89 / 0.88 & +0.10 (0.021) & +0.34 ($<$0.001) & \ensuremath{-}0.056 (0.30) & 0.34\\
Gradient boosting & 0.866 / 0.832 & 0.74 / 0.80 & 0.82 / 0.62 & 0.89 / 0.91 & +0.06 (0.20) & +0.20 (0.036) & \ensuremath{-}0.035 (0.51) & 0.20\\
XGBoost & 0.886 / 0.849 & 0.76 / 0.84 & 0.83 / 0.66 & 0.90 / 0.92 & +0.08 (0.076) & +0.17 (0.043) & \ensuremath{-}0.037 (0.41) & 0.17\\
LightGBM & 0.889 / 0.845 & 0.76 / 0.82 & 0.85 / 0.66 & 0.91 / 0.92 & +0.06 (0.20) & +0.19 (0.016) & \ensuremath{-}0.043 (0.34) & 0.19\\
CatBoost & 0.874 / 0.829 & 0.75 / 0.85 & 0.82 / 0.61 & 0.89 / 0.91 & +0.09 (0.034) & +0.21 (0.024) & \ensuremath{-}0.045 (0.38) & 0.21\\
\bottomrule
\end{tabular}
\end{table*}

\input{sections/results_part2}

%% file: sections/results_part2.tex
\subsection{Sources of the gender gap}
\label{sec:res-mech}
Three analyses point to the sex composition of the cohort. First, sex is
encoded in the features: under the same speaker-level cross-validation, the recorded sex
was predicted with an AUC of \ProxyLrAuc{} by logistic regression and
\ProxyXgbAuc{} by XGBoost on all 752 features, and with \ProxyTopAuc{} using
only the 50 features selected for \PD{} detection. A model that never sees
the \texttt{gender} column can therefore still tell women from men, as
imaging models do with protected attributes~\cite{glocker2023algorithmic}.

Second, the \PD{} scores are shifted by sex within each diagnosis. Averaged
over repeats, the reference XGBoost model gave healthy men a mean score of
\MechPooledHCM{} and healthy women \MechPooledHCF; a randomly chosen healthy
man scored higher than a randomly chosen healthy woman with probability
\MechPooledHCAuc{} (Mann--Whitney $p=\MechPooledHCP$). Among patients the
shift was smaller (\MechPooledPDM{} vs \MechPooledPDF; probability
\MechPooledPDAuc, $p=\MechPooledPDP$). Since 82\% of the men in the cohort
are patients, a model that rewards male voice characteristics fits the
training data better, and a single threshold then produces more false
positives among men and more false negatives among women.

Third, calibration was similar for the two sexes. Both were over-predicted
to a similar degree (calibration intercept \CalRawFInt{} for women and
\CalRawMInt{} for men; slopes \CalRawFSlope{} and \CalRawMSlope), and Platt
scaling fitted on inner folds removed most of the miscalibration for both
(\cref{sec:res-calibration}). What differs is the ranking within sex:
healthy men overlap more with patients, as the lower AUC for men also
shows.

\input{sections/results_part3}

\subsection{Explanations}
\label{sec:res-xai}
\begin{figure*}[!t]
\centering
\includegraphics[width=\textwidth]{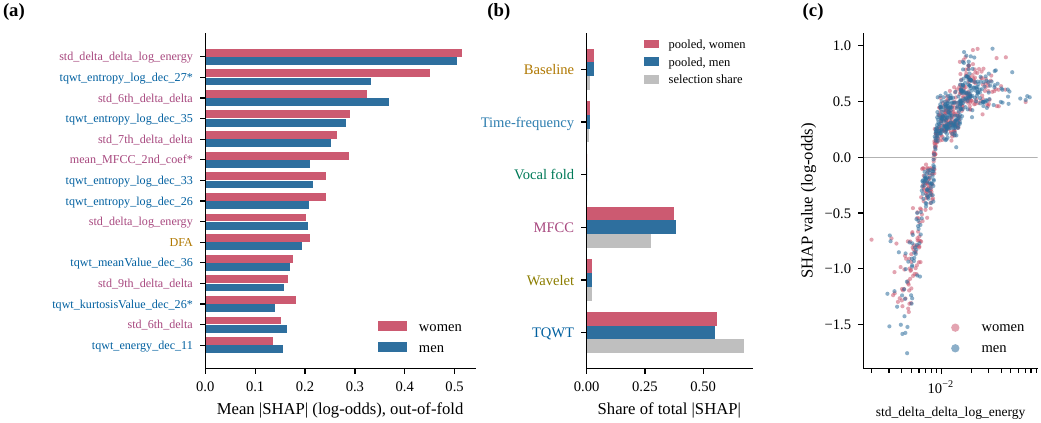}
\caption{Out-of-fold SHAP attributions of the reference XGBoost model.
(a)~Fifteen most important features, mean $|$SHAP$|$ on women's and men's
recordings; label colour gives the feature family; $^{\ast}$significant sex
difference ($q<0.05$). (b)~Share of total attribution by feature family for
women and men, and share of the 50 selected features. (c)~SHAP value of the
most important feature against its value, by sex.}
\label{fig:shap}
\end{figure*}

\Cref{fig:shap} and \cref{tab:shap} summarise the out-of-fold SHAP
attributions of the reference model. Feature selection was moderately
stable: the Nogueira index was \ShapNogueira{} and the mean Jaccard
similarity between the 50 selected sets was \ShapJaccard. Of the
\ShapEverSel{} features selected at least once, \ShapSelHalf{} were selected
in at least half of the folds and \ShapSelAll{} in all of them. Importance
rankings were consistent between repeats (mean Spearman $\rho=\ShapRhoRep$;
\ShapTopOverlapRep\% overlap of the top 20).

The model relied mostly on two families. TQWT features, 57\% of the
feature set, accounted for \FamTqwtAll\% of the total attribution, and MFCC
features, 11\% of the set, for \FamMfccAll\%; baseline dysphonia measures
contributed \FamBaseAll\% and vocal-fold features were never selected. The
most important features were \ShapTopA, \ShapTopB{} and \ShapTopC, that is,
the variability of energy dynamics and the entropy of mid-frequency TQWT
sub-bands, in line with the energy and entropy features emphasised in the
award paper. All 50 features selected by its single split were selected at
least once here (mean selection frequency \ShapOrigSelFreq), and
\ShapOrigTopOverlap\% of its top 20 features were also in our top 20.

The pooled model explained women and men in almost the same way: the
importance rankings computed on their recordings had a Spearman
correlation of \ShapRhoFMPooled, and no family share differed between the
sexes. \ShapNsigSex{} of the 30 most important features were significantly
more important for one sex after correction, all of them for women. The
most marked was \texttt{tqwt\_entropy\_log\_dec\_27}, whose value pushed
predictions towards \PD{} in women but had almost no relation to the
prediction in men.

The decoupled models diverged. Trained separately, the female and male
models ranked features very differently (Spearman
$\rho=\ShapDecCrossRho$ between them; \ShapDecCrossTop\% overlap of the top
20). This divergence is much larger than their own instability between
repeats ($\rho=\ShapDecWithinFRho$ for the female and \ShapDecWithinMRho{}
for the male model; top-20 overlaps \ShapDecWithinFTop\% and
\ShapDecWithinMTop\%). For example, DFA was the second most important
feature of the male model but was not used by the female model, and the
mean of the second MFCC was second for women but ranked far down for men.
The male model also leaned more on baseline dysphonia measures
(\FamBaseDecM\% of its attribution vs \FamBaseDecF\% for women). These
differences agree with the sex-specific attributions reported by Briscoe
\textit{et al.}~\cite{briscoe2026interpretable}, but they describe models
that were less accurate than the pooled one and that were trained on few
healthy men, so they should be read as hypotheses about sex-specific
acoustic markers rather than as findings.

\subsection{Calibration}
\label{sec:res-calibration}
\begin{figure}[!t]
\centering
\includegraphics[width=\columnwidth]{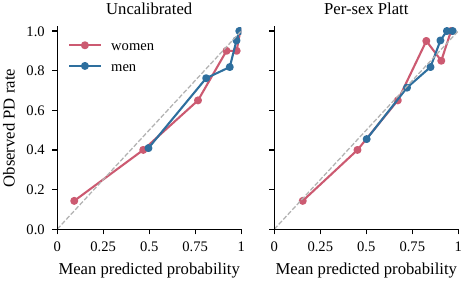}
\caption{Reliability of the reference XGBoost speaker scores by sex, before
and after per-sex Platt scaling fitted on inner folds (six quantile bins of
the repeat-averaged scores).}
\label{fig:calibration}
\end{figure}

The reference model was overconfident: its calibration slope was
\CalRawAllSlope{} and its intercept \CalRawAllInt{} (95\% CI \CalRawAllIntLo{}
to \CalRawAllIntHi), meaning that it over-predicted \PD{} and spread its
probabilities too widely. Mean predicted probability was \CalRawFMeanPred{}
for women against an observed rate of \CalRawFObs, and \CalRawMMeanPred{} for
men against \CalRawMObs. Platt scaling fitted on the inner folds brought the
intercepts to \CalPoolFInt{} and \CalPoolMInt{} and the slopes to
\CalPoolFSlope{} and \CalPoolMSlope; a separate scaling per sex
(\cref{fig:calibration}) gave similar values (\CalSexFInt{} and \CalSexMInt;
slopes \CalSexFSlope{} and \CalSexMSlope). Recalibration therefore helps
both sexes equally and leaves the error-rate gap, which depends on the
threshold, to the strategies above.

%% file: sections/results_part3.tex
\subsection{Gender-aware modelling and bias mitigation}
\label{sec:res-mitigation}
\begin{figure*}[!t]
\centering
\includegraphics[width=\textwidth]{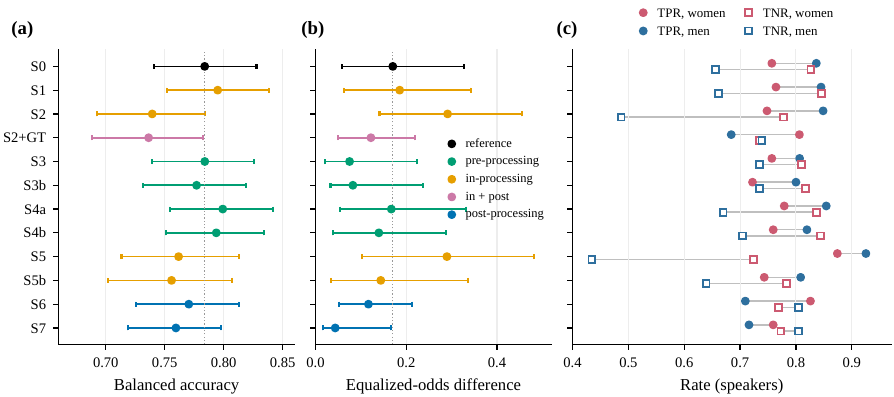}
\caption{Bias mitigation. (a)~Balanced accuracy against equalized-odds
difference for every strategy (95\% bootstrap CIs); colours give the stage
at which sex information enters. (b)~True-positive and true-negative rates
of women and men under each strategy.}
\label{fig:mitigation}
\end{figure*}

\Cref{tab:mitigation} and \cref{fig:mitigation} compare the strategies with
the reference model S0 (balanced accuracy \MSzeroBacc, EOD \MSzeroEod).

Several strategies left the gap in place. Giving the model the recorded
sex as an input (S1) changed almost nothing (EOD \MSoneEod; men's
specificity \MSoneSpecM), as expected when the features already encode sex.
Reweighing (S4a) and group-balanced weights (S4b) raised balanced accuracy
slightly, to \MSfouraBacc{} and \MSfourbBacc, but kept most of the gap
(EOD \MSfouraEod{} and \MSfourbEod).

Some made it worse. Decoupled sex-specific models (S2) lost
discrimination (AUC \MStwoAuc{} against \MSzeroAuc) and widened the gap
(EOD \MStwoEod), with men's specificity falling to \MStwoSpecM; each male
model had about 18 healthy men to learn from. Sex-specific thresholds
narrowed the gap of the decoupled models (S2+GT, EOD \MStwogtEod) but did
not restore their accuracy. The reductions approach with XGBoost as the base
learner (S5) also failed (EOD \MSfiveEod, balanced accuracy \MSfiveBacc).
The reason is overfitting of the constraint: in \EgNfolds{} refitted folds
the randomised classifier reached \EgTrainAcc{} accuracy on its training
recordings, where the equalized-odds constraint was met almost exactly (mean
EOD \EgTrainEod), but the held-out recordings showed a mean EOD of
\EgTestEod. With a logistic-regression base learner (S5b), which cannot
memorise the training data, the gap was \MSfivebEod{} at a balanced
accuracy of \MSfivebBacc.

Four strategies narrowed the gap at little or no cost in balanced
accuracy. Sex-conditional standardisation (S3) reduced the EOD to
\MSthreeEod{} (paired change \MSthreeDEod, 95\% CI \MSthreeDEodLo{} to
\MSthreeDEodHi) while keeping the AUC (\MSthreeAuc) and balanced accuracy
(\MSthreeBacc) of the reference. Men's specificity rose from \MSzeroSpecM{}
to \MSthreeSpecM, and the specificity gap was no longer significant
($p=\MSthreeSpecGapP$). S3 acted on the score shift itself: the mean score
of healthy men fell from \MechPooledHCM{} to \MechNormHCM, that of healthy
women rose from \MechPooledHCF{} to \MechNormHCF, and the probability that a
healthy man outscored a healthy woman dropped from \MechPooledHCAuc{} to
\MechNormHCAuc. Standardising against same-sex controls (S3b) gave an EOD
of \MSthreebEod{} and a balanced accuracy of \MSthreebBacc. Post-processing
gave the most equal error rates: sex-specific thresholds (S6) reached an EOD
of \MSsixEod{} and equalized-odds post-processing (S7) \MSsevenEod. Both
changed balanced accuracy (by \MSsixDBacc{} and \MSsevenDBacc), mostly
through men's sensitivity, which fell from \MSzeroSensM{} to \MSsixSensM{}
and \MSsevenSensM; this is the levelling-down pattern reported for fairness
methods in other medical domains~\cite{zhang2022improving,pfohl2021empirical}.
With sex-specific thresholds the sensitivity gap even reversed and now
favoured women ($p=\MSsixSensGapP$).

With 23 healthy men, none of the reductions in EOD was statistically
significant on its own in the paired bootstrap; the only significant change
was the increase for decoupled models (\MStwoDEod, $p=\MStwoDEodP$).

\begin{table*}[!t]
\centering
\caption{Gender-aware modelling and bias-mitigation strategies (XGBoost unless
noted; speaker level, mean over 10 repeats, 95\% bootstrap CI).
$\Delta$BAcc: change against S0 with Holm-adjusted paired-bootstrap
$p$-value. AUC in italics: unchanged scores, only the thresholds differ.
Stage: pre-, in- or post-processing.}
\label{tab:mitigation}
\footnotesize
\begin{tabular}{@{}llccccccc@{}}
\toprule
 & Strategy & Stage & AUC & Balanced accuracy & $\Delta$BAcc ($p$) & TPR (F / M) & TNR (F / M) & EOD \\
\midrule
% --- table body (inlined) ---
S0 & Pooled, sex-blind (reference) & -- & 0.877 & 0.784 [0.741, 0.828] & -- & 0.76 / 0.84 & 0.83 / 0.66 & 0.17 [0.06, 0.33]\\
\addlinespace[1pt]
S1 & Pooled + sex as feature & in & 0.878 & 0.795 [0.752, 0.838] & +0.011 (0.11) & 0.76 / 0.84 & 0.85 / 0.66 & 0.19 [0.06, 0.34]\\
S2 & Decoupled sex-specific models & in & 0.835 & 0.739 [0.692, 0.784] & \ensuremath{-}0.044 (0.005) & 0.75 / 0.85 & 0.78 / 0.49 & 0.29 [0.14, 0.45]\\
S2+GT & Decoupled + sex-specific thresholds & in+post & 0.835 & 0.736 [0.688, 0.783] & \ensuremath{-}0.048 (0.005) & 0.81 / 0.68 & 0.73 / 0.74 & 0.12 [0.05, 0.22]\\
\addlinespace[1pt]
S3 & Sex-conditional standardisation & pre & 0.876 & 0.784 [0.739, 0.826] & +0.000 (1.00) & 0.76 / 0.81 & 0.81 / 0.73 & 0.07 [0.02, 0.22]\\
S3b & Standardisation to same-sex controls & pre & 0.866 & 0.777 [0.731, 0.819] & \ensuremath{-}0.007 (1.00) & 0.72 / 0.80 & 0.82 / 0.73 & 0.08 [0.03, 0.24]\\
S4a & Reweighing (Kamiran--Calders) & pre & 0.882 & 0.799 [0.754, 0.842] & +0.015 (0.33) & 0.78 / 0.85 & 0.84 / 0.67 & 0.17 [0.05, 0.33]\\
S4b & Group-balanced weights & pre & 0.882 & 0.794 [0.751, 0.834] & +0.010 (1.00) & 0.76 / 0.82 & 0.84 / 0.70 & 0.14 [0.04, 0.29]\\
\addlinespace[1pt]
S5 & Exponentiated gradient, XGBoost & in & 0.817 & 0.762 [0.713, 0.813] & \ensuremath{-}0.022 (0.44) & 0.87 / 0.93 & 0.72 / 0.43 & 0.29 [0.10, 0.48]\\
S5b & Exponentiated gradient, logistic & in & 0.798 & 0.756 [0.702, 0.807] & \ensuremath{-}0.028 (0.27) & 0.74 / 0.81 & 0.78 / 0.64 & 0.14 [0.03, 0.34]\\
\addlinespace[1pt]
S6 & Sex-specific thresholds & post & \textit{0.877} & 0.770 [0.726, 0.813] & \ensuremath{-}0.013 (0.44) & 0.83 / 0.71 & 0.77 / 0.80 & 0.12 [0.05, 0.21]\\
S7 & Equalized-odds post-processing & post & \textit{0.877} & 0.759 [0.719, 0.798] & \ensuremath{-}0.024 (0.063) & 0.76 / 0.72 & 0.77 / 0.80 & 0.04 [0.02, 0.17]\\
\bottomrule
\end{tabular}
\end{table*}

\subsection{Cross-sex transfer and training composition}
\label{sec:res-transfer}
\begin{figure}[!t]
\centering
\includegraphics[width=\columnwidth]{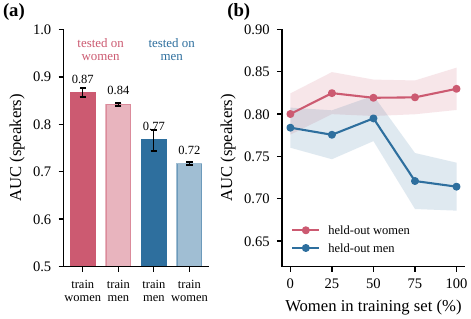}
\caption{(a)~Speaker-level AUC within each sex (10$\times$5-fold CV) and
after training on the other sex (10 seeds; bars: 95\% CI of the mean).
(b)~AUC on held-out women and men when the share of women in a training
set of fixed size varies (\CReps{} repetitions; band: 95\% CI of the mean).}
\label{fig:transfer}
\end{figure}

Models trained on one sex and tested on the other reproduced the error
pattern of the pooled model in exaggerated form (\cref{fig:transfer}a).
A model trained only on women ranked men worse than a model trained on men
(AUC \TCrossMAuc{} against \TWithinMAuc) and flagged most healthy men as
\PD{} (specificity \TCrossMSpec, sensitivity \TCrossMSens). A model trained
only on men ranked women nearly as well as a model trained on women (AUC
\TCrossFAuc{} against \TWithinFAuc), but its threshold missed half of the
women with \PD{} (sensitivity \TCrossFSens). Within each sex, women were
easier to classify than men (AUC \TWithinFAuc{} against \TWithinMAuc), in
line with the small number of healthy men.

At a fixed training size, the share of women in the training data mattered
more for men than for women (\cref{fig:transfer}b). Moving from no women to
only women changed the AUC on held-out women from \CZeroF{} to \CFullF{}
(slope \CSlopeF{} per 100 percentage points, 95\% CI \CSlopeFLo{} to
\CSlopeFHi) and the AUC on held-out men from \CZeroM{} to \CFullM{} (slope
\CSlopeM, 95\% CI \CSlopeMLo{} to \CSlopeMHi). The overall AUC was highest
with a balanced mix (\CHalfAll{} at 50\%), which supports sex-balanced
data collection.

\input{sections/results_effects}

%% file: sections/results_effects.tex
\subsection{Acoustic signatures by sex}
\label{sec:res-effects}
\begin{figure}[!t]
\centering
\includegraphics[width=\columnwidth]{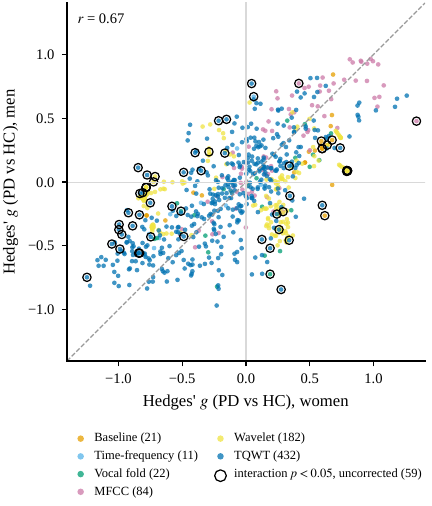}
\caption{Effect size (Hedges' $g$) of \PD{} versus \HC{} for each of the 752
features in women and in men, computed on speaker means and coloured by
feature family. Circles mark features with an uncorrected interaction
$p<0.05$; none survives Benjamini--Hochberg correction.}
\label{fig:effects}
\end{figure}

Model-free statistics on the speaker means point the same way
(\cref{fig:effects}). After correction for \EffNfeat{} tests, \EffNdx{}
features differed between patients and controls with sex as a covariate.
The \PD{} effect sizes in women and men were positively correlated
($r=\EffCorr$), and no feature had a significant diagnosis $\times$ sex
interaction after correction (smallest $q=\EffMinQint$; \EffNpintUncorr{}
features had an uncorrected $p<0.05$, somewhat more than the 38 expected
by chance).
The effects tended to be larger in women (median $|g|$ \EffMedAbsgF{}
against \EffMedAbsgM; larger in women for \EffNabsgFgtM{} of the
\EffNfeat{} features), and far more features reached significance within
women than within men (\EffNFonly{} only in women, \EffNMonly{} only in
men, \EffNboth{} in both), a contrast that also reflects the 41 healthy
women against 23 healthy men. Sex itself had large effects: among the
controls alone, \EffNsexHCLarge{} features differed between men and women
by $|g|\ge 0.8$. \PD{} therefore shifts these features in broadly the same
direction in both sexes, while the larger differences between men's and
women's voices, together with the sex-dependent prevalence of the cohort,
give a model room to confuse one with the other. \Cref{tab:interactions}
in the Appendix lists the features with the strongest, though
non-significant, interactions.

%% file: sections/discussion.tex
% ===========================================================================
\section{Discussion}
\label{sec:discussion}
% ===========================================================================

\subsection{Performance at the speaker level}
The headline accuracy of the award paper, 0.885, is what the original
pipeline typically produces when recordings are split: its mean over 100
random recording-level splits was \SplitRecAccMean. On speakers it had
never heard, the same pipeline averaged \SplitSpkAccMean{} over 100
speaker-level splits, and only \SplitSpkFracAboveAward\% of those splits
reached 0.885. The inflation appeared in every model family, it was largest
for models that can match a test recording to a near-duplicate in the
training set, and the features themselves identify the speaker of most
recordings. Speaker-level results on this dataset,
ours included, cluster around an AUC of 0.83 to 0.88 and accuracies in the
mid-0.8s~\cite{sakar2019comparative,yang2025optimizing,kumar2025complexity,briscoe2026interpretable,twala2026evaluation},
and we suggest treating recording-level results on it as measuring
something other than diagnosis of new patients.

Within the speaker-level results, the choice of algorithm mattered less
than the evaluation. The two gradient-boosting libraries were best, but the
AUC range across all ten families was only \AucMin{} to \AucMax. Averaging
the three recordings of a speaker helped more than most model changes, and
the threshold mattered a great deal: at 0.5, accuracy looked good because
most speakers in the dataset are patients, while specificity was near
\BXgbSpecHalf. For a screening tool, a specificity of that order would send
almost half of healthy people for unnecessary follow-up.

\subsection{Interpreting the gender gap}
The gender audit found the same pattern in every model family: lower
specificity and higher sensitivity for men. This is what one expects when a
model's scores are shifted upwards for one group. Three observations point
to the sex composition of the cohort as the cause. First, the recorded sex
is predictable from the acoustic features with an AUC of \ProxyXgbAuc{}
(\cref{sec:res-mech}), so leaving the \texttt{gender} column out does not
make a model blind to it. Second, men make up 57\% of the patients but
only 36\% of the controls, so in this cohort a male voice is itself weak
evidence of \PD. Third, the shift is visible directly in the scores:
healthy men received higher \PD{} scores than healthy women. Accuracy
cannot reveal any of this when prevalence differs by group, because the
extra false positives among men and the extra false negatives among women
cancel out in the totals. Deployed as trained, these models would refer
healthy men for follow-up more often and would miss more women with \PD,
the group on which less of the speech evidence is based~\cite{rusz2022speech}.

\input{sections/discussion_part2}

%% file: sections/discussion_part2.tex
\input{sections/discussion_mitigation}

\subsection{Interpreting the explanations}
The out-of-fold attributions were reproducible at the family level: the
same small set of energy-dynamics, MFCC and TQWT features dominated each
repeat, and the family shares did not depend on the split. Individual feature ranks were less stable, as expected
when hundreds of correlated features compete for 50 slots, which is a
reason to report explanations at the family level or as selection
frequencies rather than as a single ranked list from one split. The pooled
model explained women and men alike, yet it made different errors for
them; similar explanations are therefore no evidence of fair behaviour. The
few sex-specific attributions we found point to features whose meaning may
differ with voice pitch. A TQWT sub-band covers a fixed frequency range, so
whether it contains a speaker's fundamental, its harmonics, or the region
below it depends on the speaker's fundamental frequency, which is typically
much lower in men. Effects specific to women, such as the subharmonic
phonation reported in women with \PD{}~\cite{hertrich1995gender}, would then
surface in different sub-bands for women and men. This is a hypothesis that
the feature table alone cannot test.

\subsection{Recommendations}
Our results suggest a short checklist for studies of \PD{} detection from
speech, and in particular for this dataset:
\begin{enumerate}
\item Split by speaker, and say so. Report results per speaker, after
aggregating each speaker's recordings.
\item Fit every learned step, including feature selection and the decision
threshold, inside the training folds.
\item Report sensitivity and specificity, not only accuracy, and report
them for women and men with confidence intervals.
\item Test sex gaps against a permutation null that keeps the prevalence of
each group fixed, and do not read accuracy parity as fairness when
prevalence differs.
\item Check whether the features encode sex and whether the scores of
healthy speakers differ by sex.
\item Compute explanations out of fold and report their stability.
\item Release code, folds and predictions.
\end{enumerate}

\subsection{Limitations}
\label{sec:limitations}
The study uses a single cohort from one clinic, one language and one
task, sustained /a/, so we cannot say how
the results transfer to other populations, recording conditions or speech
tasks; such transfer is known to be poor between public \PD{} voice
datasets~\cite{twala2026evaluation}. The public file holds extracted
features, not audio, which rules out representations learned from raw
speech, such as self-supervised models~\cite{chen2022wavlm}, and checks of
the feature extraction itself. The binary \texttt{gender} attribute is of
unknown provenance and leaves out people who are not described by it. The
file also lacks age, disease duration, severity and medication state, so we
could not examine whether these explain part of the sex differences, and
the healthy men are only 23 people, which makes every estimate that
involves them uncertain. Patients and controls were sampled separately, so
the 75\% prevalence of the cohort is not that of any screening population;
thresholds, predictive values and the direction of error trade-offs will
change with the target population and should be set for it. Finally, we
examined many metrics and strategies on one dataset. We report confidence
intervals and corrected tests, but the work is best read as a careful audit
of one benchmark rather than as a validated clinical tool.

%% file: sections/discussion_mitigation.tex
\subsection{Choosing a mitigation}
Post-processing equalised error rates most directly, but mostly by lowering
the sensitivity for men, which brings women no benefit, and the
equalized-odds version makes randomised decisions that are hard to defend
at the bedside.
Sex-specific thresholds avoid randomisation and are familiar from
laboratory medicine, where many reference ranges differ by sex; using the
recorded sex openly at decision time is arguably more transparent than
letting a model infer it from proxies~\cite{lipton2018mitigating}. They
still need the sex of each person at prediction time, and they inherit the
uncertainty of thresholds estimated from about 18 healthy men per training
fold.

Sex-conditional standardisation (S3) was the most attractive option in this
study. It acts on the representation, so the model no longer receives the
sex-related offsets that it otherwise turns into evidence of \PD; it kept
the AUC and balanced accuracy of the reference model, needed no
randomisation, and more than halved the equalized-odds difference, although
with so few healthy men that reduction remains uncertain. It also
corresponds to a common practice in speech processing, normalising
features per speaker group, and to the clinical habit of interpreting voice
measures against sex-specific norms. Its weakness is the same as that of
any group-based method: it relies on a binary attribute and on enough
training data in each group.

Three popular options did not help here. Adding sex as a feature does
nothing when the features already encode sex. Training separate models
halves the data and leaves the male model with very few controls. And
fairness-constrained training with a flexible learner satisfied the
constraint on data it had memorised but not on new speakers, a reminder
that fairness constraints, like accuracy, have to be checked out of sample.
The composition experiment showed that men's AUC fell when men were
under-represented in training, so recruiting more healthy men, and
sex-balanced cohorts in general, would address the problem at its source.

Which fairness criterion to target is a clinical choice. Because the
prevalence of \PD{} differs by sex, a model cannot in general be calibrated
within each sex and have equal error rates at the same
time~\cite{kleinberg2017inherent,chouldechova2017fair}. For screening, equal
sensitivity is the most defensible minimum, since a missed diagnosis is the
costliest error; specificity matters too, because it decides how many
healthy people are referred. S3 moved both sensitivity and specificity
towards parity without lowering overall accuracy, which is why we prefer it
here.

%% file: sections/conclusion.tex
% ===========================================================================
\section{Conclusion}
\label{sec:conclusion}
% ===========================================================================
\input{sections/conclusion_body}

\section*{Ethics statement}
This is a secondary analysis of a public, de-identified dataset. According
to its authors, the recordings were collected with informed consent and the
study was approved by the Clinical Research Ethics Committee of Bahcesehir
University~\cite{sakar2019comparative}. No new data were collected.

\section*{Data and code availability}
The dataset is available from the UCI Machine Learning
Repository~\cite{uci2018pd}. The code, fold assignments, stored out-of-fold
predictions and result tables needed to regenerate every number and figure
in this paper are released at
\url{https://github.com/ParisaRostaami/gender-aware-pd-speech}.

%% file: sections/conclusion_body.tex
Re-evaluated at the level of the speaker, the award-winning pipeline for
detecting \PD{} from sustained vowels still works, but less well than its
original numbers suggested, and not equally well for women and men. The
original accuracy of 0.885 reflects splitting recordings of the same voices
across training and test sets; on unseen speakers the same pipeline averages
\SplitSpkAccMean, and the best nested models reach an AUC of \BXgbAuc.
Similar accuracy for women and men did not mean equal treatment: every
model we tried flagged healthy men more often and missed \PD{} in women more
often, because the features encode sex and the cohort links sex to
diagnosis. Of the strategies we
compared, standardising features within each sex narrowed the gap without
any loss of accuracy, while post-processing equalised error rates at the
cost of sensitivity for men. The explanations were stable at the level of
feature families and alike for both sexes, which is a reminder that similar
explanations do not imply similar errors. Sex-balanced recruitment,
external validation and analyses of raw speech are the next steps.

%% file: sections/appendix.tex
% ===========================================================================
\section{Hyperparameter grids}
\label{app:grids}
% ===========================================================================
\Cref{tab:grids} lists the grid of each model family and how often each
setting was chosen by the inner cross-validation across the 50 outer folds.
Settings not listed are library defaults, except: 300 trees for RF, ET, GB,
XGBoost and LightGBM; learning rate 0.05 for the boosting models; row and
column subsampling of 0.9 for XGBoost and LightGBM; 500 iterations for
CatBoost; one hidden layer of 64 units for the MLP; distance-weighted
neighbours for $k$-NN; standardisation of the selected features for LR,
SVM, $k$-NN and the MLP.

\begin{table}[!t]
\centering
\caption{Hyperparameter grids (number of outer folds, out of 50, in which
each setting was selected).}
\label{tab:grids}
\scriptsize
\begin{tabular}{@{}lp{0.68\columnwidth}@{}}
\toprule
Model & Grid (selection count) \\
\midrule
% --- table body (inlined) ---
Logistic regression & C=0.01 (20); C=0.1 (24); C=1.0 (6)\\
SVM (RBF) & C=0.3 (6); C=1.0 (7); C=3.0 (37)\\
k-NN & k=5 (10); k=15 (19); k=31 (21)\\
MLP & alpha=0.001 (15); alpha=0.1 (35)\\
Random forest & max\_features=sqrt (20); max\_features=0.3 (30)\\
Extra trees & max\_features=sqrt (11); max\_features=0.3 (39)\\
Gradient boosting & max\_depth=2 (20); max\_depth=3 (30)\\
XGBoost & max\_depth=3 (21); max\_depth=5 (29)\\
LightGBM & num\_leaves=7 (20); num\_leaves=31 (30)\\
CatBoost & depth=3 (23); depth=5 (27)\\
\bottomrule
\end{tabular}
\end{table}

% ===========================================================================
\section{Re-running the original analysis}
\label{app:repro}
% ===========================================================================
The original script loads the data, makes one 70/30 split of the
recordings stratified by class and gender (seed 42), ranks features with
Extra Trees on the training recordings, keeps the top 50, trains random
forest, gradient boosting and XGBoost, and evaluates them on the test
recordings at a 0.5 threshold. We ran it unchanged except for the file
paths. The split is reproduced exactly (227 test recordings: 110 from women
and 117 from men; 169 \PD{} and 58 \HC). The accuracies differ slightly from
the published ones (\cref{tab:protocols}) because the Extra-Trees ranking
and the boosted trees depend on library versions; the published values came
from earlier versions of scikit-learn and XGBoost. These differences are
small next to the effect of the splitting unit and next to the spread across
random splits (\cref{fig:protocols}).

% ===========================================================================
\section{Additional results}
\label{app:extra}
% ===========================================================================
\Cref{tab:interactions} lists the eight features with the strongest
diagnosis $\times$ sex interaction in the effect-size analysis of
\cref{sec:res-effects}; none of them survives the Benjamini--Hochberg
correction. \Cref{tab:shap} gives the ten features with the highest
out-of-fold mean $|$SHAP$|$ for the reference model, how often each was
selected across the 50 outer folds, and its mean attribution on women's
and men's recordings.

\begin{table}[!t]
\centering
\caption{Features with the strongest diagnosis $\times$ sex interaction
(speaker means; Hedges' $g$ for \PD{} vs \HC{} in women and men;
Benjamini--Hochberg $q$ of the interaction).}
\label{tab:interactions}
\scriptsize
\begin{tabular}{@{}llrrr@{}}
\toprule
Feature & Family & $g_{\mathrm{F}}$ & $g_{\mathrm{M}}$ & $q$ \\
\midrule
% --- table body (inlined) ---
\texttt{tqwt\_energy\_dec\_18} & TQWT & +0.28 & \ensuremath{-}0.84 & 0.30\\
\texttt{det\_LT\_entropy\_shannon\_9\_coef} & Wavelet & \ensuremath{-}0.29 & +0.24 & 0.54\\
\texttt{mean\_7th\_delta\_delta} & MFCC & +0.29 & \ensuremath{-}0.23 & 0.54\\
\texttt{tqwt\_meanValue\_dec\_24} & TQWT & +0.34 & \ensuremath{-}0.46 & 0.54\\
\texttt{tqwt\_TKEO\_mean\_dec\_16} & TQWT & \ensuremath{-}0.81 & \ensuremath{-}0.08 & 0.54\\
\texttt{tqwt\_TKEO\_mean\_dec\_23} & TQWT & \ensuremath{-}0.40 & +0.23 & 0.54\\
\texttt{ddpJitter} & Baseline & +0.60 & +0.26 & 0.54\\
\texttt{rapJitter} & Baseline & +0.60 & +0.26 & 0.54\\
\bottomrule
\end{tabular}
\end{table}

\begin{table}[!t]
\centering
\caption{The ten features with the highest out-of-fold mean $|$SHAP$|$ for
the pooled XGBoost model: selection frequency over the 50 outer folds,
importance overall and on women's and men's recordings, and the
Benjamini--Hochberg $q$ of the sex difference.}
\label{tab:shap}
\scriptsize
\setlength{\tabcolsep}{2.2pt}
\begin{tabular}{@{}llccccc@{}}
\toprule
Feature & Family & Sel. & All & F & M & $q$ \\
\midrule
% --- table body (inlined) ---
\texttt{std\_delta\_delta\_log\_energy} & MFCC & 1.00 & 0.509 & 0.515 & 0.504 & 0.82\\
\texttt{tqwt\_entropy\_log\_dec\_27} & TQWT & 1.00 & 0.389 & 0.450 & 0.331 & 0.003\\
\texttt{std\_6th\_delta\_delta} & MFCC & 1.00 & 0.347 & 0.324 & 0.367 & 0.79\\
\texttt{tqwt\_entropy\_log\_dec\_35} & TQWT & 0.96 & 0.286 & 0.290 & 0.283 & 0.84\\
\texttt{std\_7th\_delta\_delta} & MFCC & 0.92 & 0.258 & 0.264 & 0.252 & 0.79\\
\texttt{mean\_MFCC\_2nd\_coef} & MFCC & 1.00 & 0.247 & 0.287 & 0.210 & 0.003\\
\texttt{tqwt\_entropy\_log\_dec\_33} & TQWT & 0.46 & 0.229 & 0.242 & 0.216 & 0.79\\
\texttt{tqwt\_entropy\_log\_dec\_26} & TQWT & 0.96 & 0.225 & 0.243 & 0.208 & 0.36\\
\texttt{std\_delta\_log\_energy} & MFCC & 1.00 & 0.204 & 0.201 & 0.207 & 0.82\\
\texttt{DFA} & Baseline & 0.58 & 0.202 & 0.210 & 0.194 & 0.79\\
\bottomrule
\end{tabular}
\end{table}

% ===========================================================================
\section{Reporting checklist}
\label{app:tripod}
% ===========================================================================
\Cref{tab:tripod} maps the main TRIPOD+AI items for model development and
internal validation~\cite{collins2024tripod} to the sections of this paper.

\begin{table}[!t]
\centering
\caption{Where selected TRIPOD+AI items are addressed.}
\label{tab:tripod}
\scriptsize
\begin{tabular}{@{}p{0.55\columnwidth}p{0.36\columnwidth}@{}}
\toprule
Item & Location \\
\midrule
Data source, participants, eligibility & \cref{sec:materials}; \cite{sakar2019comparative} \\
Outcome and predictors & \cref{sec:materials}, \cref{tab:cohort} \\
Sample size and missing data & \cref{sec:materials} (no missing values) \\
Analytical methods, tuning, selection & \cref{sec:pipeline}, \cref{app:grids} \\
Internal validation (speaker-level) & \cref{sec:protocols} \\
Performance with uncertainty & \cref{sec:stats}, \cref{tab:benchmark} \\
Calibration & \cref{sec:res-calibration} \\
Fairness and subgroup performance & \cref{sec:res-sex,sec:res-mitigation} \\
Model explanations & \cref{sec:res-xai} \\
Limitations & \cref{sec:limitations} \\
Code and data availability & Data and code availability statement \\
\bottomrule
\end{tabular}
\end{table}

%% file: main.bbl
% Generated by IEEEtran.bst, version: 1.14 (2015/08/26)
\begin{thebibliography}{10}
\providecommand{\url}[1]{#1}
\csname url@samestyle\endcsname
\providecommand{\newblock}{\relax}
\providecommand{\bibinfo}[2]{#2}
\providecommand{\BIBentrySTDinterwordspacing}{\spaceskip=0pt\relax}
\providecommand{\BIBentryALTinterwordstretchfactor}{4}
\providecommand{\BIBentryALTinterwordspacing}{\spaceskip=\fontdimen2\font plus
\BIBentryALTinterwordstretchfactor\fontdimen3\font minus
  \fontdimen4\font\relax}
\providecommand{\BIBforeignlanguage}[2]{{%
\expandafter\ifx\csname l@#1\endcsname\relax
\typeout{** WARNING: IEEEtran.bst: No hyphenation pattern has been}%
\typeout{** loaded for the language `#1'. Using the pattern for}%
\typeout{** the default language instead.}%
\else
\language=\csname l@#1\endcsname
\fi
#2}}
\providecommand{\BIBdecl}{\relax}
\BIBdecl

\bibitem{gbd2018parkinson}
{GBD 2016 Parkinson's Disease Collaborators}, ``Global, regional, and national
  burden of {P}arkinson's disease, 1990--2016: a systematic analysis for the
  {G}lobal {B}urden of {D}isease {S}tudy 2016,'' \emph{The Lancet Neurology},
  vol.~17, no.~11, pp. 939--953, 2018.

\bibitem{postuma2015mds}
R.~B. Postuma, D.~Berg, M.~Stern \emph{et~al.}, ``{MDS} clinical diagnostic
  criteria for {P}arkinson's disease,'' \emph{Movement Disorders}, vol.~30,
  no.~12, pp. 1591--1601, 2015.

\bibitem{logemann1978frequency}
J.~A. Logemann, H.~B. Fisher, B.~Boshes, and E.~R. Blonsky, ``Frequency and
  cooccurrence of vocal tract dysfunctions in the speech of a large sample of
  {P}arkinson patients,'' \emph{Journal of Speech and Hearing Disorders},
  vol.~43, no.~1, pp. 47--57, 1978.

\bibitem{rusz2011quantitative}
J.~Rusz, R.~Cmejla, H.~Ruzickova, and E.~Ruzicka, ``Quantitative acoustic
  measurements for characterization of speech and voice disorders in early
  untreated {P}arkinson's disease,'' \emph{The Journal of the Acoustical
  Society of America}, vol. 129, no.~1, pp. 350--367, 2011.

\bibitem{little2009suitability}
M.~A. Little, P.~E. McSharry, E.~J. Hunter, J.~Spielman, and L.~O. Ramig,
  ``Suitability of dysphonia measurements for telemonitoring of {P}arkinson's
  disease,'' \emph{IEEE Transactions on Biomedical Engineering}, vol.~56,
  no.~4, pp. 1015--1022, 2009.

\bibitem{tsanas2012novel}
A.~Tsanas, M.~A. Little, P.~E. McSharry, J.~Spielman, and L.~O. Ramig, ``Novel
  speech signal processing algorithms for high-accuracy classification of
  {P}arkinson's disease,'' \emph{IEEE Transactions on Biomedical Engineering},
  vol.~59, no.~5, pp. 1264--1271, 2012.

\bibitem{sakar2019comparative}
C.~O. Sakar, G.~Serbes, A.~Gunduz, H.~C. Tunc, H.~Nizam, B.~E. Sakar,
  M.~Tutuncu, T.~Aydin, M.~E. Isenkul, and H.~Apaydin, ``A comparative analysis
  of speech signal processing algorithms for {P}arkinson's disease
  classification and the use of the tunable {Q}-factor wavelet transform,''
  \emph{Applied Soft Computing}, vol.~74, pp. 255--263, 2019.

\bibitem{wooten2004male}
G.~F. Wooten, L.~J. Currie, V.~E. Bovbjerg, J.~K. Lee, and J.~Patrie, ``Are men
  at greater risk for {P}arkinson's disease than women?'' \emph{Journal of
  Neurology, Neurosurgery \& Psychiatry}, vol.~75, no.~4, pp. 637--639, 2004.

\bibitem{rajkomar2018ensuring}
A.~Rajkomar, M.~Hardt, M.~D. Howell, G.~Corrado, and M.~H. Chin, ``Ensuring
  fairness in machine learning to advance health equity,'' \emph{Annals of
  Internal Medicine}, vol. 169, no.~12, pp. 866--872, 2018.

\bibitem{obermeyer2019dissecting}
Z.~Obermeyer, B.~Powers, C.~Vogeli, and S.~Mullainathan, ``Dissecting racial
  bias in an algorithm used to manage the health of populations,''
  \emph{Science}, vol. 366, no. 6464, pp. 447--453, 2019.

\bibitem{chen2023algorithmic}
R.~J. Chen, J.~J. Wang, D.~F.~K. Williamson, T.~Y. Chen, J.~Lipkova, M.~Y. Lu,
  S.~Sahai, and F.~Mahmood, ``Algorithmic fairness in artificial intelligence
  for medicine and healthcare,'' \emph{Nature Biomedical Engineering}, vol.~7,
  no.~6, pp. 719--742, 2023.

\bibitem{briscoe2026interpretable}
D.~K. Briscoe, R.~Velasco~Castedo, P.~Clarke, D.~Di~Stella, and J.~D. Deng,
  ``Interpretable voice-based {P}arkinson's detection: Sex-specific acoustic
  biomarkers with subject-level nested cross-validation,'' \emph{Biomedical
  Signal Processing and Control}, vol. 126, p. 111014, 2026.

\bibitem{twala2026evaluation}
B.~Twala, ``Evaluation design, class imbalance, and cross-dataset
  generalisation in voice-based {P}arkinson's disease detection: A
  reproducibility report,'' \emph{Intelligence-Based Medicine}, vol.~16, p.
  100499, 2026.

\bibitem{rostami2026kdsc}
P.~Rostami and A.~Fursule, ``Gender-aware explainable {AI} for {P}arkinson's
  disease detection using speech biomarkers,'' Kansas Data Science Consortium
  (KDSC), 2026, {Best Paper Award}.

\bibitem{sakar2013collection}
B.~E. Sakar, M.~E. Isenkul, C.~O. Sakar, A.~Sertbas, F.~Gurgen, S.~Delil,
  H.~Apaydin, and O.~Kursun, ``Collection and analysis of a {P}arkinson speech
  dataset with multiple types of sound recordings,'' \emph{IEEE Journal of
  Biomedical and Health Informatics}, vol.~17, no.~4, pp. 828--834, 2013.

\bibitem{selesnick2011tqwt}
I.~W. Selesnick, ``Wavelet transform with tunable {Q}-factor,'' \emph{IEEE
  Transactions on Signal Processing}, vol.~59, no.~8, pp. 3560--3575, 2011.

\bibitem{gunduz2019deep}
H.~Gunduz, ``Deep learning-based {P}arkinson's disease classification using
  vocal feature sets,'' \emph{IEEE Access}, vol.~7, pp. 115\,540--115\,551,
  2019.

\bibitem{yang2025optimizing}
Z.~Yang, H.~Zhou, S.~Srivastav, J.~G. Shaffer, K.~E. Abraham, S.~M. Naandam,
  and S.~Kakraba, ``Optimizing {P}arkinson's disease prediction: A comparative
  analysis of data aggregation methods using multiple voice recordings via an
  automated artificial intelligence pipeline,'' \emph{Data}, vol.~10, no.~1,
  p.~4, 2025.

\bibitem{kumar2025complexity}
A.~Kumar, M.~Gyanchandani, and S.~Shukla, ``Data complexity-aware feature
  selection with symmetric splitting for robust {P}arkinson's disease
  detection,'' \emph{Symmetry}, vol.~18, no.~1, p.~22, 2026.

\bibitem{howlader2026classification}
D.~Howlader, T.~Ahmed, M.~M. Rahman, M.~A. Rahaman, and M.~M. Islam,
  ``Classification of {P}arkinson's disease status from sustained-vowel
  acoustic features: A participant-level machine learning benchmark,'' medRxiv
  preprint (version 2), 2026.

\bibitem{tuncer2019novel}
T.~Tuncer and S.~Dogan, ``A novel octopus based {P}arkinson's disease and
  gender recognition method using vowels,'' \emph{Applied Acoustics}, vol. 155,
  pp. 75--83, 2019.

\bibitem{demir2022simple}
F.~Demir, K.~Siddique, M.~Alswaitti, K.~Demir, and A.~Sengur, ``A simple and
  effective approach based on a multi-level feature selection for automated
  {P}arkinson's disease detection,'' \emph{Journal of Personalized Medicine},
  vol.~12, no.~1, p.~55, 2022.

\bibitem{solana2021analysis}
G.~Solana-Lavalle and R.~Rosas-Romero, ``Analysis of voice as an assisting tool
  for detection of {P}arkinson's disease and its subsequent clinical
  interpretation,'' \emph{Biomedical Signal Processing and Control}, vol.~66,
  p. 102415, 2021.

\bibitem{meral2025finetuned}
M.~Meral, F.~Ozbilgin, and F.~Durmus, ``Fine-tuned machine learning classifiers
  for diagnosing {P}arkinson's disease using vocal characteristics: A
  comparative analysis,'' \emph{Diagnostics}, vol.~15, no.~5, p. 645, 2025.

\bibitem{qadir2025enhancing}
J.~A. Qadir, ``Enhancing {P}arkinson's disease detection by combining {SMOTE}
  and feature selection for improved machine learning classification using
  voice recordings,'' \emph{Journal of Voice}, 2025, in press.

\bibitem{saeb2017need}
S.~Saeb, L.~Lonini, A.~Jayaraman, D.~C. Mohr, and K.~P. Kording, ``The need to
  approximate the use-case in clinical machine learning,'' \emph{GigaScience},
  vol.~6, no.~5, p. gix019, 2017.

\bibitem{little2017using}
M.~A. Little, G.~Varoquaux, S.~Saeb, L.~Lonini, A.~Jayaraman, D.~C. Mohr, and
  K.~P. Kording, ``Using and understanding cross-validation strategies.
  {P}erspectives on {S}aeb et al.'' \emph{GigaScience}, vol.~6, no.~5, p.
  gix020, 2017.

\bibitem{chaibubneto2019detecting}
E.~Chaibub~Neto \emph{et~al.}, ``Detecting the impact of subject
  characteristics on machine learning-based diagnostic applications,''
  \emph{npj Digital Medicine}, vol.~2, p.~99, 2019.

\bibitem{tougui2021impact}
I.~Tougui, A.~Jilbab, and J.~El~Mhamdi, ``Impact of the choice of
  cross-validation techniques on the results of machine learning-based
  diagnostic applications,'' \emph{Healthcare Informatics Research}, vol.~27,
  no.~3, pp. 189--199, 2021.

\bibitem{ozbolt2022things}
A.~S. Ozbolt, L.~Moro-Vel{\'a}zquez, I.~A. Lina, A.~Butala, and N.~Dehak,
  ``Things to consider when automatically detecting {P}arkinson's disease using
  the phonation of sustained vowels: Analysis of methodological issues,''
  \emph{Applied Sciences}, vol.~12, no.~3, p. 991, 2022.

\bibitem{kapoor2023leakage}
S.~Kapoor and A.~Narayanan, ``Leakage and the reproducibility crisis in
  machine-learning-based science,'' \emph{Patterns}, vol.~4, no.~9, p. 100804,
  2023.

\bibitem{haaxma2007gender}
C.~A. Haaxma, B.~R. Bloem, G.~F. Borm \emph{et~al.}, ``Gender differences in
  {P}arkinson's disease,'' \emph{Journal of Neurology, Neurosurgery \&
  Psychiatry}, vol.~78, no.~8, pp. 819--824, 2007.

\bibitem{cerri2019parkinson}
S.~Cerri, L.~Mus, and F.~Blandini, ``{P}arkinson's disease in women and men:
  What's the difference?'' \emph{Journal of Parkinson's Disease}, vol.~9,
  no.~3, pp. 501--515, 2019.

\bibitem{holmes2000voice}
R.~J. Holmes, J.~M. Oates, D.~J. Phyland, and A.~J. Hughes, ``Voice
  characteristics in the progression of {P}arkinson's disease,''
  \emph{International Journal of Language \& Communication Disorders}, vol.~35,
  no.~3, pp. 407--418, 2000.

\bibitem{skodda2011gender}
S.~Skodda, W.~Visser, and U.~Schlegel, ``Gender-related patterns of dysprosody
  in {P}arkinson disease and correlation between speech variables and motor
  symptoms,'' \emph{Journal of Voice}, vol.~25, no.~1, pp. 76--82, 2011.

\bibitem{rusz2022speech}
J.~Rusz, T.~Tykalov{\'a}, M.~Novotn{\'y}, D.~Zogala,
  E.~R{\r{u}}{\v{z}}i{\v{c}}ka, and P.~Du{\v{s}}ek, ``Automated speech analysis
  in early untreated {P}arkinson's disease: Relation to gender and dopaminergic
  transporter imaging,'' \emph{European Journal of Neurology}, vol.~29, no.~1,
  pp. 81--90, 2022.

\bibitem{jeancolas2022voice}
L.~Jeancolas, G.~Mangone, D.~Petrovska-Delacr{\'e}taz \emph{et~al.}, ``Voice
  characteristics from isolated rapid eye movement sleep behavior disorder to
  early {P}arkinson's disease,'' \emph{Parkinsonism \& Related Disorders},
  vol.~95, pp. 86--91, 2022.

\bibitem{akhaddar2026sex}
H.~Akhaddar, P.~Plantinga, M.~Ravanelli, and T.~Glatard, ``Sex differences in
  the detection of {P}arkinson's disease from speech,'' arXiv preprint
  arXiv:2611.24741, 2026.

\bibitem{hardt2016equality}
M.~Hardt, E.~Price, and N.~Srebro, ``Equality of opportunity in supervised
  learning,'' in \emph{Advances in Neural Information Processing Systems},
  vol.~29, 2016.

\bibitem{kleinberg2017inherent}
J.~Kleinberg, S.~Mullainathan, and M.~Raghavan, ``Inherent trade-offs in the
  fair determination of risk scores,'' in \emph{8th Innovations in Theoretical
  Computer Science Conference (ITCS 2017)}, ser. LIPIcs, vol.~67, 2017, pp.
  43:1--43:23.

\bibitem{chouldechova2017fair}
A.~Chouldechova, ``Fair prediction with disparate impact: A study of bias in
  recidivism prediction instruments,'' \emph{Big Data}, vol.~5, no.~2, pp.
  153--163, 2017.

\bibitem{kamiran2012preprocessing}
F.~Kamiran and T.~Calders, ``Data preprocessing techniques for classification
  without discrimination,'' \emph{Knowledge and Information Systems}, vol.~33,
  no.~1, pp. 1--33, 2012.

\bibitem{agarwal2018reductions}
A.~Agarwal, A.~Beygelzimer, M.~Dud{\'\i}k, J.~Langford, and H.~Wallach, ``A
  reductions approach to fair classification,'' in \emph{Proceedings of the
  35th International Conference on Machine Learning}, ser. Proceedings of
  Machine Learning Research, vol.~80, 2018, pp. 60--69.

\bibitem{dwork2018decoupled}
C.~Dwork, N.~Immorlica, A.~T. Kalai, and M.~Leiserson, ``Decoupled classifiers
  for group-fair and efficient machine learning,'' in \emph{Proceedings of the
  1st Conference on Fairness, Accountability and Transparency}, ser.
  Proceedings of Machine Learning Research, vol.~81, 2018, pp. 119--133.

\bibitem{larrazabal2020gender}
A.~J. Larrazabal, N.~Nieto, V.~Peterson, D.~H. Milone, and E.~Ferrante,
  ``Gender imbalance in medical imaging datasets produces biased classifiers
  for computer-aided diagnosis,'' \emph{Proceedings of the National Academy of
  Sciences}, vol. 117, no.~23, pp. 12\,592--12\,594, 2020.

\bibitem{seyyedkalantari2021underdiagnosis}
L.~Seyyed-Kalantari, H.~Zhang, M.~B.~A. McDermott, I.~Y. Chen, and M.~Ghassemi,
  ``Underdiagnosis bias of artificial intelligence algorithms applied to chest
  radiographs in under-served patient populations,'' \emph{Nature Medicine},
  vol.~27, no.~12, pp. 2176--2182, 2021.

\bibitem{pfohl2021empirical}
S.~R. Pfohl, A.~Foryciarz, and N.~H. Shah, ``An empirical characterization of
  fair machine learning for clinical risk prediction,'' \emph{Journal of
  Biomedical Informatics}, vol. 113, p. 103621, 2021.

\bibitem{zhang2022improving}
H.~Zhang, N.~Dullerud, K.~Roth, L.~Oakden-Rayner, S.~Pfohl, and M.~Ghassemi,
  ``Improving the fairness of chest {X}-ray classifiers,'' in \emph{Proceedings
  of the Conference on Health, Inference, and Learning}, ser. Proceedings of
  Machine Learning Research, vol. 174, 2022, pp. 204--233.

\bibitem{lundberg2017unified}
S.~M. Lundberg and S.-I. Lee, ``A unified approach to interpreting model
  predictions,'' in \emph{Advances in Neural Information Processing Systems},
  vol.~30, 2017, pp. 4765--4774.

\bibitem{lundberg2020local}
S.~M. Lundberg, G.~Erion, H.~Chen, A.~DeGrave, J.~M. Prutkin, B.~Nair, R.~Katz,
  J.~Himmelfarb, N.~Bansal, and S.-I. Lee, ``From local explanations to global
  understanding with explainable {AI} for trees,'' \emph{Nature Machine
  Intelligence}, vol.~2, no.~1, pp. 56--67, 2020.

\bibitem{ghassemi2021false}
M.~Ghassemi, L.~Oakden-Rayner, and A.~L. Beam, ``The false hope of current
  approaches to explainable artificial intelligence in health care,'' \emph{The
  Lancet Digital Health}, vol.~3, no.~11, pp. e745--e750, 2021.

\bibitem{aas2021explaining}
K.~Aas, M.~Jullum, and A.~L{\o}land, ``Explaining individual predictions when
  features are dependent: More accurate approximations to {S}hapley values,''
  \emph{Artificial Intelligence}, vol. 298, p. 103502, 2021.

\bibitem{nogueira2018stability}
S.~Nogueira, K.~Sechidis, and G.~Brown, ``On the stability of feature selection
  algorithms,'' \emph{Journal of Machine Learning Research}, vol.~18, no. 174,
  pp. 1--54, 2018.

\bibitem{heidari2016sager}
S.~Heidari, T.~F. Babor, P.~De~Castro, S.~Tort, and M.~Curno, ``Sex and gender
  equity in research: rationale for the {SAGER} guidelines and recommended
  use,'' \emph{Research Integrity and Peer Review}, vol.~1, p.~2, 2016.

\bibitem{ambroise2002selection}
C.~Ambroise and G.~J. McLachlan, ``Selection bias in gene extraction on the
  basis of microarray gene-expression data,'' \emph{Proceedings of the National
  Academy of Sciences}, vol.~99, no.~10, pp. 6562--6566, 2002.

\bibitem{chen2016xgboost}
T.~Chen and C.~Guestrin, ``{XGBoost}: A scalable tree boosting system,'' in
  \emph{Proceedings of the 22nd ACM SIGKDD International Conference on
  Knowledge Discovery and Data Mining}, 2016, pp. 785--794.

\bibitem{ke2017lightgbm}
G.~Ke, Q.~Meng, T.~Finley, T.~Wang, W.~Chen, W.~Ma, Q.~Ye, and T.-Y. Liu,
  ``{LightGBM}: A highly efficient gradient boosting decision tree,'' in
  \emph{Advances in Neural Information Processing Systems}, vol.~30, 2017, pp.
  3146--3154.

\bibitem{prokhorenkova2018catboost}
L.~Prokhorenkova, G.~Gusev, A.~Vorobev, A.~V. Dorogush, and A.~Gulin,
  ``{CatBoost}: unbiased boosting with categorical features,'' in
  \emph{Advances in Neural Information Processing Systems}, vol.~31, 2018, pp.
  6638--6648.

\bibitem{youden1950index}
W.~J. Youden, ``Index for rating diagnostic tests,'' \emph{Cancer}, vol.~3,
  no.~1, pp. 32--35, 1950.

\bibitem{chicco2020mcc}
D.~Chicco and G.~Jurman, ``The advantages of the {M}atthews correlation
  coefficient ({MCC}) over {F1} score and accuracy in binary classification
  evaluation,'' \emph{BMC Genomics}, vol.~21, p.~6, 2020.

\bibitem{guo2017calibration}
C.~Guo, G.~Pleiss, Y.~Sun, and K.~Q. Weinberger, ``On calibration of modern
  neural networks,'' in \emph{Proceedings of the 34th International Conference
  on Machine Learning}, ser. Proceedings of Machine Learning Research, vol.~70,
  2017, pp. 1321--1330.

\bibitem{efron1993introduction}
B.~Efron and R.~J. Tibshirani, \emph{An Introduction to the Bootstrap}.\hskip
  1em plus 0.5em minus 0.4em\relax New York: Chapman \& Hall, 1993.

\bibitem{varoquaux2018cross}
G.~Varoquaux, ``Cross-validation failure: Small sample sizes lead to large
  error bars,'' \emph{NeuroImage}, vol. 180, pp. 68--77, 2018.

\bibitem{lee1998frequency}
L.~Lee and R.~C. Rose, ``A frequency warping approach to speaker
  normalization,'' \emph{IEEE Transactions on Speech and Audio Processing},
  vol.~6, no.~1, pp. 49--60, 1998.

\bibitem{weerts2023fairlearn}
H.~Weerts, M.~Dud{\'\i}k, R.~Edgar, A.~Jalali, R.~Lutz, and M.~Madaio,
  ``Fairlearn: Assessing and improving fairness of {AI} systems,''
  \emph{Journal of Machine Learning Research}, vol.~24, no. 257, pp. 1--8,
  2023.

\bibitem{vancalster2019calibration}
B.~Van~Calster, D.~J. McLernon, M.~van Smeden, L.~Wynants, and E.~W.
  Steyerberg, ``Calibration: the {A}chilles heel of predictive analytics,''
  \emph{BMC Medicine}, vol.~17, p. 230, 2019.

\bibitem{platt1999probabilistic}
J.~C. Platt, ``Probabilistic outputs for support vector machines and
  comparisons to regularized likelihood methods,'' in \emph{Advances in Large
  Margin Classifiers}, A.~J. Smola, P.~Bartlett, B.~Sch{\"o}lkopf, and
  D.~Schuurmans, Eds.\hskip 1em plus 0.5em minus 0.4em\relax MIT Press, 1999,
  pp. 61--74.

\bibitem{lakens2013effect}
D.~Lakens, ``Calculating and reporting effect sizes to facilitate cumulative
  science: a practical primer for t-tests and {ANOVA}s,'' \emph{Frontiers in
  Psychology}, vol.~4, p. 863, 2013.

\bibitem{benjamini1995fdr}
Y.~Benjamini and Y.~Hochberg, ``Controlling the false discovery rate: a
  practical and powerful approach to multiple testing,'' \emph{Journal of the
  Royal Statistical Society: Series B (Methodological)}, vol.~57, no.~1, pp.
  289--300, 1995.

\bibitem{glocker2023algorithmic}
B.~Glocker, C.~Jones, M.~Bernhardt, and S.~Winzeck, ``Algorithmic encoding of
  protected characteristics in chest {X}-ray disease detection models,''
  \emph{eBioMedicine}, vol.~89, p. 104467, 2023.

\bibitem{lipton2018mitigating}
Z.~C. Lipton, A.~Chouldechova, and J.~McAuley, ``Does mitigating {ML}'s impact
  disparity require treatment disparity?'' in \emph{Advances in Neural
  Information Processing Systems}, vol.~31, 2018, pp. 8125--8135.

\bibitem{hertrich1995gender}
I.~Hertrich and H.~Ackermann, ``Gender-specific vocal dysfunctions in
  {P}arkinson's disease: electroglottographic and acoustic analyses,''
  \emph{Annals of Otology, Rhinology \& Laryngology}, vol. 104, no.~3, pp.
  197--202, 1995.

\bibitem{chen2022wavlm}
S.~Chen, C.~Wang, Z.~Chen, Y.~Wu, S.~Liu, Z.~Chen, J.~Li, N.~Kanda,
  T.~Yoshioka, X.~Xiao \emph{et~al.}, ``{WavLM}: Large-scale self-supervised
  pre-training for full stack speech processing,'' \emph{IEEE Journal of
  Selected Topics in Signal Processing}, vol.~16, no.~6, pp. 1505--1518, 2022.

\bibitem{uci2018pd}
C.~O. Sakar, G.~Serbes, A.~Gunduz, H.~Nizam, and B.~E. Sakar, ``{P}arkinson's
  disease classification,'' UCI Machine Learning Repository, 2018.

\bibitem{collins2024tripod}
G.~S. Collins, K.~G.~M. Moons, P.~Dhiman \emph{et~al.}, ``{TRIPOD+AI}
  statement: updated guidance for reporting clinical prediction models that use
  regression or machine learning methods,'' \emph{BMJ}, vol. 385, p. e078378,
  2024.

\end{thebibliography}
